\RequirePackage{fix-cm}
\documentclass{svjour3}                     

\usepackage{amsmath,amssymb,xspace,subfigure}
\usepackage{amsfonts}
\usepackage[usenames,dvipsnames]{xcolor}
\usepackage[]{graphicx}
\usepackage{url}
\usepackage{hyperref}
\usepackage{fullpage}
\usepackage{url}
\usepackage{float}
\usepackage{bm}
\usepackage{soul}
\usepackage{changes}

\usepackage{algorithmic}
\usepackage{algorithm}

\graphicspath{{./Figures/}}

\smartqed  
\usepackage{graphicx}
\begin{document}

\title{Nonlinear Periodic Dynamics of Magnetic Soft Robotic Structures via Discrete Differential Geometry and Harmonic Balance Method}


\author{Hanyu Zhang, Bohan Zhang, Dezhong Tong, \\ Abhishek Ghosh, Mokarram Hossain, Mingchao Liu, Weicheng Huang}


\institute{Hanyu Zhang, Bohan Zhang, Weicheng Huang \at
              School of Engineering, Newcastle University, Newcastle upon Tyne, NE1 7RU, UK \\
              Dezhong Tong \at Robotics Department, University of Michigan, Ann Arbor, MI 48109, USA \\
              Abhishek Ghosh, Mokarram Hossain \at
              Faculty of Science and Engineering, Swansea University, Swansea, SA1 8EN, United Kingdom\\
              Mingchao Liu \at 
              Department of Mechanical Engineering, University of Birmingham, Birmingham, B15 2TT, UK \\
             Corresponding author: weicheng.huang@newcastle.ac.uk (W.H.)
              }

\date{Received: date / Accepted: date}

\maketitle

\begin{abstract}
Magnetically actuated flexible structures and soft robots exhibit rich nonlinear dynamic behaviors arising from large deformations, geometric nonlinearities, and time-varying magnetic excitation.
Accurately characterizing their periodic responses, bifurcations, and stability is essential for understanding their dynamic behavior and improving robotic performance.
In this work, we develop a unified computational framework combining discrete differential geometry (DDG) and the harmonic balance method (HBM) for analyzing the nonlinear periodic dynamics of magnetically actuated flexible structures and soft robots.
The framework incorporates geometrically nonlinear structural models and magneto-mechanical coupling into HBM through an alternating frequency--time procedure.
Pseudo-arclength continuation and Floquet analysis are further employed to trace nonlinear frequency-response branches and evaluate their stability.
The proposed framework is first demonstrated through four representative structural examples, including a planar magnetic rod, a spatial helical rod, a magnetic plate, and a two-dimensional continuum joint.
The results reveal a range of nonlinear dynamic phenomena, including nonlinear resonance, coexisting periodic solutions, fold bifurcations, and stable period-doubled responses.
The framework is further extended to magnetic soft robotic locomotion by incorporating velocity-dependent environmental interactions and a relative-periodic formulation that simultaneously determines periodic deformation and mean translational velocity.
Two robotic examples, involving magnetic swimming and crawling, demonstrate the prediction of steady locomotion driven by anisotropic fluid drag and frictional contact, respectively.
Harmonic convergence studies and comparisons with independent time-domain integration verify the accuracy of the computed periodic responses and locomotion speeds.
The proposed framework provides a versatile computational tool for investigating nonlinear dynamics, stability, and locomotion in magnetically actuated flexible systems, supporting the analysis and design of magnetic soft robots.

\end{abstract}

\section{Introduction}
\label{sec:introduction}

Magnetically actuated soft robots have attracted considerable attention owing to their ability to undergo large and reversible deformations under remotely applied magnetic fields \cite{lum2016shape,kim2019ferromagnetic,bastolahossain2021,martin2020enabling}.
Compared with conventional rigid robotic systems, magnetic soft robots offer enhanced structural compliance, adaptability, and contactless actuation, making them particularly promising for applications in biomedical devices, confined-space navigation, and bio-inspired locomotion \cite{koleoso2020micro,tong2025real,huang2023modeling}.
In particular, hard-magnetic soft materials, typically fabricated by embedding permanently magnetized particles into compliant polymer matrices, enable programmable shape changes through the interaction between remanent magnetization and external magnetic fields \cite{zhao2019mechanics,kim2018printing}.
Representative examples include magnetic continuum robots, artificial cilia, helical microrobots, and compliant robotic structures, whose functional behaviors rely on large geometric deformations and magneto mechanical coupling \cite{gu2020magnetic,zhang2009artificial,huang2023discrete,wang2021evolutionary,ghoshetal2026}.
Under periodic magnetic excitation, these structures may exhibit complex nonlinear dynamic responses, including nonlinear resonance, higher harmonics, multiple periodic states, and dynamic instabilities \cite{gu2020magnetic,chen2025semi}.
Understanding such behaviors is essential for characterizing their dynamic performance and identifying stable operating conditions.

Accurately predicting the mechanical behavior of magnetic soft structures remains challenging because of the strong coupling between geometric nonlinearities, structural elasticity, and magnetic actuation \cite{li2025hard}.
Considerable progress has been made in both the theoretical modeling and numerical simulation of hard-magnetic soft materials.
At the continuum level, multiphysics constitutive theories have been developed to describe finite deformation and magneto-mechanical coupling \cite{zhao2019mechanics,yan2022comprehensive,lloyd2026magneto}.
For slender structures, geometrically nonlinear elastica, Kirchhoff rod, and Cosserat rod theories have been employed to investigate large bending and twisting deformations under magnetic loading \cite{wang2020hard,wang2024dynamic,sano2022kirchhoff,chen2021three,napoli2026magneto}.
At the computational level, various numerical formulations have been developed, including conventional finite element methods \cite{garcia2019magneto,moezi2025three}, the absolute nodal coordinate formulation (ANCF) \cite{wang2024dynamic,wang2025dynamic,zhou2025multi}, and corotational formulations \cite{zhang2025corotational,yang20223d}.
Related computational models have also been implemented in open-source simulation platforms such as LAMMPS \cite{jiang2023numerical,alkuino2024physics,ye2021magttice}.
These theoretical and computational developments have enabled the analysis of complex robotic systems, including magnetic continuum robots navigating through confined environments and helical robots undergoing programmable shape transformations \cite{zhou2025multi,de2025swimming}.

\begin{figure}[h]
    \centering
    \includegraphics[width=1.0\linewidth]
    {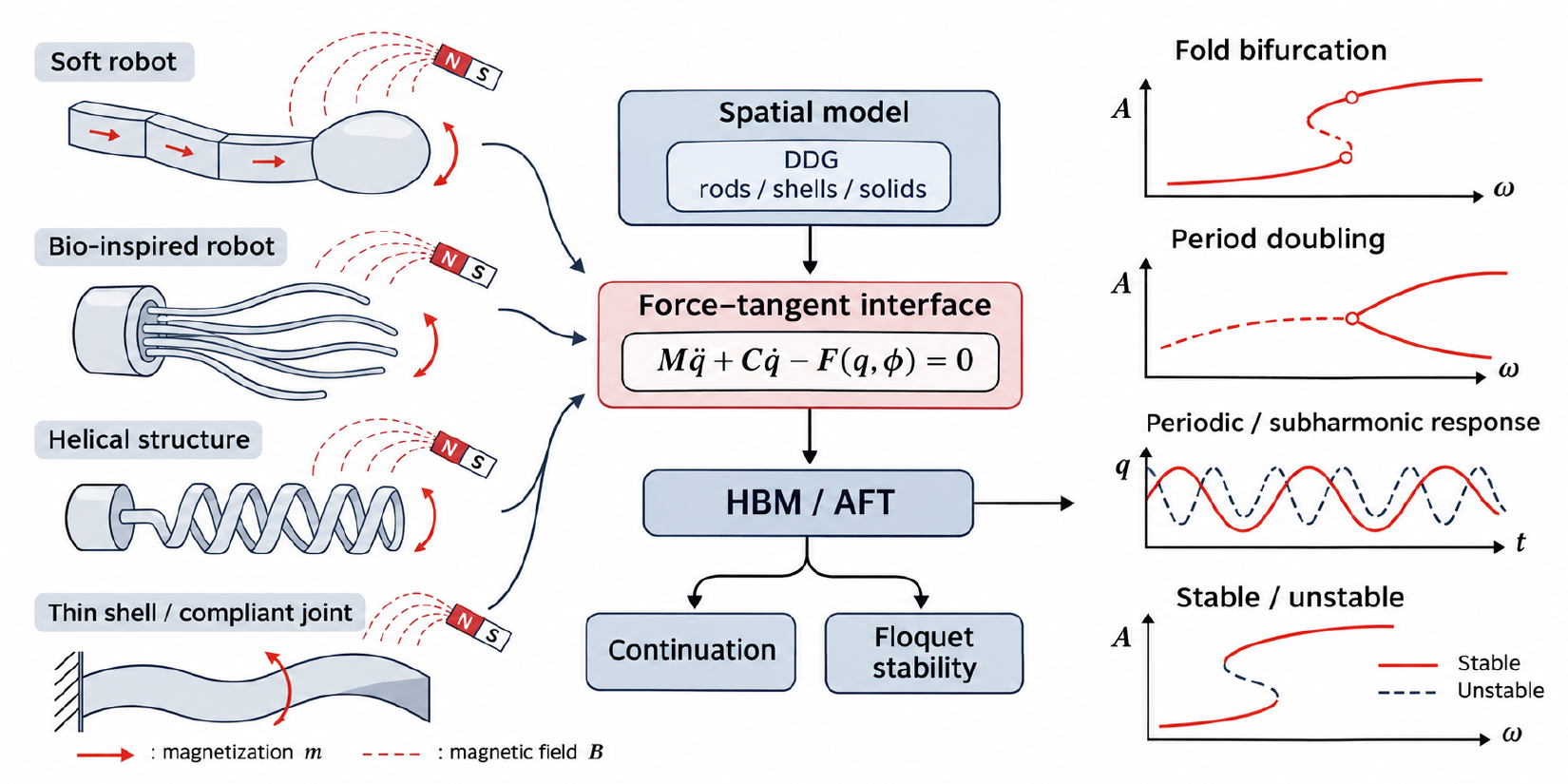}
    \caption{ Schematic overview of the proposed computational framework for investigating the nonlinear periodic dynamics of magnetically actuated flexible structures and soft robots. Discrete differential geometry (DDG) is employed to model the geometrically nonlinear deformation of rods, shells, and solids, while the harmonic balance method (HBM), combined with numerical continuation and Floquet analysis, enables the characterization of nonlinear resonance, coexisting periodic solutions, bifurcations, and dynamic stability.}
    \label{fig:overview}
\end{figure}


In parallel, discrete differential geometry (DDG) has emerged as an effective computational framework for modeling geometrically nonlinear flexible structures \cite{tong2025discrete,huang2026tutorial}.
By constructing mechanical quantities directly from discrete geometric measures, DDG provides
compact and geometrically consistent formulations for rods, plates, shells, and solids \cite{bergou2008discrete,grinspun2003discrete,chao2010simple,choi2024dismech}.
DDG-based models have been successfully applied to magnetic slender structures, cilia-inspired soft robots, and magnetic continuum robots, demonstrating their capability for capturing large deformations and nonlinear dynamics \cite{huang2023discrete,huang2023modeling,tong2025real}.
However, existing studies have primarily focused on static deformation, transient dynamics, and robotic control.
The systematic characterization of nonlinear periodic responses under magnetic actuation remains challenging, particularly when multiple periodic solutions and dynamic instabilities are involved \cite{gao2025passive}.
Conventional time-domain integration may require extensive simulations to construct frequency-response curves and generally cannot directly capture unstable periodic solutions, motivating alternative approaches for periodic response and bifurcation analysis.

On the other side, the harmonic balance method (HBM) provides an effective frequency-domain approach for directly computing periodic solutions of nonlinear dynamical systems \cite{krack2019harmonic,detroux2015harmonic}.
By representing the periodic response using a truncated Fourier series, HBM transforms the governing equations into a nonlinear algebraic system \cite{tang2020harmonic}.
Combined with the alternating frequency-time (AFT) procedure, nonlinear forces can be evaluated directly in the time domain, while numerical continuation and Floquet analysis enable the identification of nonlinear frequency-response branches and their stability \cite{cameron1989alternating}.
Coupling HBM with DDG therefore offers a promising approach for investigating the nonlinear periodic dynamics of magnetically actuated flexible structures.
In particular, the energy-based DDG formulation provides nonlinear elastic and magnetic forces together with their consistent configuration tangents, which can be directly incorporated into the HBM solver.
This combination enables the computation of stable and unstable periodic responses, including nonlinear resonances and bifurcations, across different structural geometries and dimensions.

Motivated by these considerations, this work develops a unified computational framework combining discrete differential geometry (DDG) and the harmonic balance method (HBM) to investigate the nonlinear periodic dynamics of magnetically actuated flexible structures and soft robots, as illustrated in Fig.~\ref{fig:overview}.
The framework integrates geometrically nonlinear DDG formulations and discrete magneto-mechanical potentials with HBM through an alternating frequency--time (AFT) procedure, enabling the direct computation of periodic responses without long-duration time integration.
Pseudo-arclength continuation and Floquet analysis are further incorporated to trace nonlinear frequency-response branches, identify bifurcations, and assess the stability of periodic solutions.
The proposed framework is first demonstrated through four representative structural examples, including a planar magnetic rod, a spatial helical rod, a thin magnetic plate, and a two-dimensional continuum compliant joint.
These examples reveal a variety of nonlinear dynamic phenomena, including primary resonance, coexisting periodic solutions, fold bifurcations, and stable period-doubled responses.
The framework is subsequently extended to magnetic soft robotic locomotion by incorporating velocity-dependent environmental interactions and a relative-periodic formulation that simultaneously determines periodic deformation and mean translational velocity.
Two representative robotic applications, involving magnetic swimming and crawling, demonstrate the prediction of steady locomotion driven by anisotropic fluid drag and frictional contact, respectively.
Harmonic convergence studies and comparisons with independent time-domain integration are conducted to verify the accuracy of the computed periodic responses and locomotion speeds.
Together, these results establish a versatile computational framework for characterizing nonlinear periodic dynamics, stability, and locomotion in magnetically actuated flexible systems, providing a computational basis for the analysis and design of magnetic soft robots.

The remainder of this paper is organized as follows.
Section~\ref{sec:methodology} presents the spatial discretization and HBM formulations, together with numerical continuation and Floquet stability analysis.
Section~\ref{sec:structure} investigates the nonlinear periodic responses, bifurcations, and stability of representative magnetically actuated flexible structures.
Section~\ref{sec:robots} extends the framework to magnetic soft robotic locomotion and demonstrates its application to swimming and crawling robots.
Finally, Section~\ref{sec:conclusions} summarizes the main findings and conclusions.

\section{Numerical model}
\label{sec:methodology}

The proposed computational framework combines discrete
differential geometry (DDG) with the harmonic balance
method (HBM) to investigate the nonlinear periodic
responses of flexible structures under magnetic actuation.
DDG provides a geometrically consistent spatial
discretization for rods and shells, allowing their
nonlinear elastic forces and tangent matrices to be
evaluated directly from discrete geometric quantities.
A corotational finite-element formulation is also
considered for two-dimensional continuum solids to
demonstrate the general applicability of the proposed
framework.
The spatially discretized equations of motion are
subsequently solved in the frequency domain using HBM, together with an alternating frequency-time (AFT) procedure for evaluating nonlinear forces. Numerical continuation and Floquet analysis are employed to characterize the frequency-response branches and their stability.

\subsection{Spatial Discretization and Governing Equations}
\label{sec:spatial_discretisation}

\subsubsection{Discrete differential geometry for planar beams and 3d rods}

In DDG, the flexible structures are represented by a discrete elements composed of vertices and connecting edges \cite{huang2026tutorial,tong2025discrete}.
The configuration of a rod with multiple vertices is described by the nodal positions $\boldsymbol{x}_i\in\mathbb{R}^{2}$ for
planar rods and $\boldsymbol{x}_i\in\mathbb{R}^{3}$ for spatial
rods.
The discrete edge vectors, lengths, and unit tangents
are defined as
\begin{equation}
    \boldsymbol{e}_i
    =\boldsymbol{x}_{i+1}-\boldsymbol{x}_i,
    \qquad
    l_i=\|\boldsymbol{e}_i\|,
    \qquad
    \boldsymbol{t}_i
    =\frac{\boldsymbol{e}_i}{l_i}.
    \label{eq:ddg_rod_geometry}
\end{equation}
The stretching deformation is characterized by the
change in edge length relative to its undeformed
length $\bar l_i$. The corresponding elastic energy is
\begin{equation}
    E_{\mathrm{stretch}}
    =
    \frac{1}{2}
    \sum_i
    \frac{EA_i}{\bar l_i}
    (l_i-\bar l_i)^2,
    \label{eq:ddg_rod_stretching}
\end{equation}
where $EA_i$ denotes the axial stiffness of edge $i$.
Bending deformation is characterized by the change in
orientation between adjacent edges. For a planar rod,
the discrete integrated curvature at an interior
vertex is defined as
\begin{equation}
    \kappa_i
    =
    2\tan\left(\frac{\vartheta_i}{2}\right),
    \label{eq:ddg_planar_curvature}
\end{equation}
where $\vartheta_i$ is the signed turning angle between
the adjacent edges. The bending energy is then
expressed as
\begin{equation}
    E_{\mathrm{bend}}
    =
    \frac{1}{2}
    \sum_i
    \frac{EI_i}{\bar l_i^{v}}
    (\kappa_i-\bar\kappa_i)^2,
    \label{eq:ddg_planar_bending}
\end{equation}
where $EI_i$ denotes the bending stiffness,
$\bar\kappa_i$ is the undeformed integrated curvature,
and $\bar l_i^{v}=(\bar l_{i-1}+\bar l_i)/2$
is the associated undeformed Voronoi length.
For spatial rods, both bending and twisting
deformations must be considered.
The discrete curvature binormal is obtained from adjacent
tangent vectors as
\begin{equation}
    \boldsymbol{\kappa}_i
    =
    \frac{
    2\boldsymbol{t}_{i-1}\times\boldsymbol{t}_i
    }{
    1+\boldsymbol{t}_{i-1}\cdot\boldsymbol{t}_i
    },
    \label{eq:ddg_spatial_curvature}
\end{equation}
which is valid for non-antiparallel adjacent edges.
In addition to the nodal positions, one scalar
twist angle is introduced for each edge to describe
the rotation of the material cross-section.
An orthonormal material frame is constructed
from a Bishop frame and the corresponding
twist angle. The curvature components in the
material frame, together with the discrete
integrated twist, characterize the bending
and torsional deformation.
The bending and twisting energies can be
written in the general form \cite{bergou2008discrete,bergou2010discrete}
\begin{equation}
\begin{aligned}
    E_{\mathrm{bend}}
    &=
    \frac{1}{2}
    \sum_i
    \frac{1}{\bar l_i^v}
    \left(
    \boldsymbol{\kappa}_i^{m}
    -\bar{\boldsymbol{\kappa}}_i^{m}
    \right)^{\mathsf T}
    \boldsymbol{B}_i
    \left(
    \boldsymbol{\kappa}_i^{m}
    -\bar{\boldsymbol{\kappa}}_i^{m}
    \right),
    \\
    E_{\mathrm{twist}}
    &=
    \frac{1}{2}
    \sum_i
    {\frac{1}{\bar l_i^v}}GJ_i
    \left(
    \psi_i-\bar\psi_i
    \right)^2,
\end{aligned}
\label{eq:ddg_spatial_rod_energy}
\end{equation}
where $\boldsymbol{\kappa}_i^{m}$ represents the
discrete curvature components in the material frame,
$\boldsymbol{B}_i$ is the bending stiffness matrix, and $GJ_i$ denotes the torsional stiffness, with $G$ the shear modulus.
The variable $\psi_i$ represents the integrated
twist between adjacent cross-sections, measured
consistently with the parallel-transport frame.
Quantities with an overbar refer to the
undeformed configuration.
An important consideration arises when combining
spatial rod models with HBM. Unlike time-marching
methods, HBM evaluates the rod configuration at
independent phase samples rather than sequentially
advancing a material frame through time. Therefore,
the Bishop frame is reconstructed independently
at each force evaluation using the current
configuration and fixed reference data.
This avoids artificial history dependence and
ensures that the elastic forces and their
configuration derivatives are evaluated
consistently during nonlinear iterations.

\subsubsection{Discrete differential geometry for plates, shells, and 2d solids}
\label{sec:ddg_shell_solid}

For plates and shells, DDG represents the deformable
midsurface using a triangulated mesh, with the nodal
positions serving as the primary degrees of freedom.
The deformation is characterized by changes in the
discrete first and second fundamental forms,
corresponding to in-plane stretching and out-of-plane
bending, respectively. The same geometric formulation
can be consistently reduced to two-dimensional solids
by restricting the nodal motion to a plane and retaining
only the membrane deformation.

For each triangular element \(T\), the local deformation
is characterized by the discrete first and second
fundamental forms, denoted by \(\boldsymbol{a}_T\) and
\(\boldsymbol{b}_T\), respectively.
The discrete first fundamental form is constructed from two independent
edge vectors,
\begin{equation}
    \boldsymbol{a}_T
    =
    \boldsymbol{D}_T^{\mathsf T}
    \boldsymbol{D}_T,
    \qquad
    \boldsymbol{D}_T
    =
    \begin{bmatrix}
        \boldsymbol{e}_{T,1} &
        \boldsymbol{e}_{T,2}
    \end{bmatrix},
    \label{eq:ddg_first_form}
\end{equation}
where \(\boldsymbol{e}_{T,1}\) and
\(\boldsymbol{e}_{T,2}\) are two independent edge
vectors in the current configuration.
The discrete second fundamental form
\(\boldsymbol{b}_T\) represents the local curvature
tensor in the same edge basis.
It is constructed using the mid-edge curvature
formulation, in which the curvature associated with
each triangle edge is determined from the variation
of the normals of the two adjacent triangles
\cite{zhang2026Accurate}.
Let \(\bar{\boldsymbol{a}}_T\) and
\(\bar{\boldsymbol{b}}_T\) denote the corresponding
first and second fundamental forms, respectively, in the reference
configuration.
The discrete membrane strain and bending strain are
then defined by the changes in the surface metric
and curvature, respectively,
\begin{equation}
\begin{aligned}
    \boldsymbol{\varepsilon}_T^{\mathrm m}
    &=
    \frac{1}{2}
    \bar{\boldsymbol{a}}_T^{-1}
    \left(
        \boldsymbol{a}_T
        -
        \bar{\boldsymbol{a}}_T
    \right),
    \\
    \boldsymbol{\varepsilon}_T^{\mathrm b}
    &=
    \bar{\boldsymbol{a}}_T^{-1}
    \left(
        \boldsymbol{b}_T
        -
        \bar{\boldsymbol{b}}_T
    \right).
\end{aligned}
\label{eq:ddg_shell_strains}
\end{equation}
For an isotropic elastic material, the
St.~Venant--Kirchhoff strain-energy density
can be expressed as
\begin{equation}
    \psi(\boldsymbol{\varepsilon})
    =
    \frac{\lambda}{2}
    \left[
    \operatorname{tr}
    (\boldsymbol{\varepsilon})
    \right]^2
    +
    \mu
    \operatorname{tr}
    \left(
    \boldsymbol{\varepsilon}^2
    \right),
    \label{eq:ddg_elastic_density}
\end{equation}
where $\varepsilon= \boldsymbol{\varepsilon}_T^{\mathrm m}+ \boldsymbol{\varepsilon}_T^{\mathrm b}$ is total strain, and $\lambda$ and $\mu$ are the effective
two-dimensional Lam\'e parameters under
the plane-stress assumption,
\begin{equation}
    \lambda
    =
    \frac{E\nu}{1-\nu^2},
    \qquad
    \mu
    =
    \frac{E}{2(1+\nu)}.
    \label{eq:ddg_lame_parameters}
\end{equation}
Here, $E$ and $\nu$ denote Young's modulus
and Poisson's ratio, respectively.
The total elastic energy of the discrete
plate or shell is obtained by assembling
the membrane and bending contributions
over all triangular elements \cite{chen2026better},
\begin{equation}
    E_{\mathrm{plate}}
    =
    \sum_T \bar A_T
    \left[
    h\,\psi
    \left(
    \boldsymbol{\varepsilon}_T^{\mathrm m}
    \right)
    +
    \frac{h^3}{12}\,
    \psi
    \left(
    \boldsymbol{\varepsilon}_T^{\mathrm b}
    \right)
    \right],
    \label{eq:ddg_shell_energy}
\end{equation}
where $\bar A_T$ denotes the undeformed
triangle area and $h$ is the structural
thickness.
For two-dimensional solids, the same formulation
is adopted by restricting the nodal coordinates
to $\mathbb{R}^2$. In this case, the surface
remains planar, and the bending contribution
vanishes. Consequently, the elastic energy
reduces to
\begin{equation}
    E_{\mathrm{2D}}
    =
    h\sum_T \bar A_T
    \psi
    \left(
    \boldsymbol{\varepsilon}_T^{\mathrm m}
    \right),
    \label{eq:ddg_2d_energy}
\end{equation}
where the membrane strain is evaluated from
the same discrete first fundamental form as
in the shell formulation.
Therefore, plates, shells, and two-dimensional
solids can be described within a unified
DDG-based framework using discrete geometric
measures and an energy-based formulation.
The resulting elastic forces and consistent
tangent matrices are obtained directly from
the first and second derivatives of the
corresponding elastic energy with respect
to the nodal coordinates.

\subsubsection{Nonlinear magnetic actuations and equations of motion}
\label{sec:nonlinear_forces}

For all structural models, the independent generalized
coordinates are collected into a vector
$\boldsymbol{q}\in\mathbb{R}^{n}$,
following the elimination of constrained degrees of freedom.
The elastic force vector is obtained from the gradient
of the total elastic energy,
\begin{equation}
    \boldsymbol{F}_{\mathrm{ela}}
    =
    -\frac{\partial E_{\mathrm{ela}}}
    {\partial\boldsymbol{q}},
    \label{eq:ddg_elastic_force}
\end{equation}
and the corresponding elastic tangent is
\begin{equation}
    \boldsymbol{K}_{\mathrm{ela}}
    =
    -\frac{\partial^2 E_{\mathrm{ela}}}
    {\partial\boldsymbol{q}^2}.
    \label{eq:ddg_elastic_tangent}
\end{equation}
For magnetically actuated structures, the magnetic
potential energy arises from the interaction between
the material magnetization and the externally applied
magnetic field. For a hard-magnetic material, the
magnetic potential energy can be expressed as
\begin{equation}
    E_{\mathrm{mag}}(\boldsymbol{q},\varphi)
    =
    -\frac{1}{\mu_0}\int_{\bar{\mathcal{V}}}
    \boldsymbol{B}_{r}(\boldsymbol{q},\boldsymbol{x})
    \cdot
    \boldsymbol{B}_{a}(\boldsymbol{x},\varphi)
    \,\mathrm{d}\bar{\mathcal{V}},
    \label{eq:ddg_magnetic_energy}
\end{equation}
where $\mu_0$ is the vacuum magnetic permeability,
$\boldsymbol{B}_{r}$ is the remanent magnetic flux
density measured per unit undeformed volume and carried
with the material during deformation, $\boldsymbol{x}$
is the current position of the material point,
$\boldsymbol{B}_{a}$ is the externally applied magnetic
flux density, and $\bar{\mathcal{V}}$ is the undeformed
volume of the structure. The excitation phase
is defined as $\varphi=\omega t$, where $\omega$ is the
prescribed angular frequency.
After spatial discretization, the magnetic potential
energy can be approximated by \cite{huang2023modeling,huang2023discrete,sano2022kirchhoff}
\begin{equation}
    E_{\mathrm{mag}}(\boldsymbol{q},\varphi)
    =
    -\frac{1}{\mu_0}\sum_{i}
    \bar{\mathcal{V}}_{i}\,
    \boldsymbol{B}_{r,i}(\boldsymbol{q})
    \cdot
    \boldsymbol{B}_{a}
    \left(
    \boldsymbol{x}^{c}_{i}(\boldsymbol{q}),\varphi
    \right),
    \label{eq:ddg_discrete_magnetic_energy}
\end{equation}
where $\bar{\mathcal{V}}_{i}$ is the undeformed volume
of the discrete element or integration point $i$,
$\boldsymbol{B}_{r,i}$ is its remanent flux density,
prescribed in the undeformed configuration and carried
with the element during deformation (rotated with the
element frame for rods, mapped by the deformation
gradient for plates and continua), and
$\boldsymbol{x}^{c}_{i}$ denotes its current position.
The corresponding generalized magnetic force and
its consistent force tangent, defined as the
configuration derivative at fixed phase $\varphi$, are
obtained from the first and second derivatives of
the magnetic potential energy,
\begin{equation}
    \boldsymbol{F}_{\mathrm{mag}}(\boldsymbol{q},\varphi)
    =
    -\frac{\partial E_{\mathrm{mag}}(\boldsymbol{q},\varphi)}
    {\partial\boldsymbol{q}},
    \qquad
    \boldsymbol{K}_{\mathrm{mag}}(\boldsymbol{q},\varphi)
    :=
    \left.
    \frac{\partial
    \boldsymbol{F}_{\mathrm{mag}}(\boldsymbol{q},\varphi)}
    {\partial\boldsymbol{q}}
    \right|_{\varphi}
    =
    -\frac{\partial^{2}
    E_{\mathrm{mag}}(\boldsymbol{q},\varphi)}
    {\partial\boldsymbol{q}^{2}},
    \label{eq:ddg_magnetic_force_tangent}
\end{equation}
where the excitation phase is held fixed during
differentiation. This formulation naturally
accounts for the nonlinear dependence of magnetic
forces on the structural configuration, including
the effects of deformation-induced magnetization
rotation and spatial variations in the applied
magnetic field.
Combining the elastic, magnetic, and other applied forces, including velocity-dependent drag and friction, the total generalized force is expressed as
\begin{equation}
    \boldsymbol{F}(\boldsymbol{q},\dot{\boldsymbol{q}},\varphi)
    =
    \boldsymbol{F}_{\mathrm{ela}}(\boldsymbol{q})
    +
    \boldsymbol{F}_{\mathrm{mag}}
    (\boldsymbol{q},\varphi)+
    \boldsymbol{F}_{\mathrm{ext}}
    (\boldsymbol{q},\dot{\boldsymbol{q}},\varphi),
\label{eq:ddg_total_force}
\end{equation}
where $\boldsymbol{F}_{\mathrm{ext}}$ represents
additional external forces, such as gravity
and mechanical loading, and may also contain
velocity-dependent environmental forces such as
hydrodynamic drag and regularized friction.
The semi-discrete equations of motion for all
structural models can therefore be written in
the unified form
\begin{equation}
    \boldsymbol{M}\ddot{\boldsymbol{q}}
    +
    \boldsymbol{C}\dot{\boldsymbol{q}}
    -
    \boldsymbol{F}(\boldsymbol{q},\dot{\boldsymbol{q}},\varphi)
    =
    \boldsymbol{0},
    \label{eq:method_semidiscrete}
\end{equation}
where $\boldsymbol{M}$ and $\boldsymbol{C}$
denote the generalized mass and damping matrices,
respectively. Both matrices are assumed to be
independent of the instantaneous configuration
in the present formulation.
The consistent configuration and velocity tangents of the total generalized force are defined as
\begin{equation}
\begin{aligned}
    \boldsymbol{K}_{q}
    &:=\left.\frac{\partial\boldsymbol{F}}{\partial\boldsymbol{q}}\right|_{\dot{\boldsymbol q},\varphi}
    =\boldsymbol{K}_{\mathrm{ela}}+\boldsymbol{K}_{\mathrm{mag}}+\boldsymbol{K}_{\mathrm{ext},q},\\
    \boldsymbol{K}_{v}
    &:=\left.\frac{\partial\boldsymbol{F}}{\partial\dot{\boldsymbol{q}}}\right|_{\boldsymbol q,\varphi}
    =\boldsymbol{K}_{\mathrm{ext},v},
\end{aligned}
    \label{eq:method_force_tangent}
\end{equation}
where $\boldsymbol{K}_{\mathrm{ext},q}=\partial\boldsymbol{F}_{\mathrm{ext}}/\partial\boldsymbol{q}$ and
$\boldsymbol{K}_{\mathrm{ext},v}=\partial\boldsymbol{F}_{\mathrm{ext}}/\partial\dot{\boldsymbol{q}}$.
For the four structural examples considered in Sec.~\ref{sec:structure}, the nonlinear force is
configuration dependent only and $\boldsymbol{K}_{v}=\boldsymbol{0}$.
Consequently, each structural formulation provides
a common computational interface,
\begin{equation}
    (\boldsymbol{q},\dot{\boldsymbol{q}},\varphi)
    \longmapsto
    \left(
    \boldsymbol{F},
    \boldsymbol{K}_{q},
    \boldsymbol{K}_{v}
    \right).
    \label{eq:force_tangent_map}
\end{equation}
This unified force-tangent interface allows the
nonlinear geometric and magnetic contributions to
be consistently incorporated into the harmonic balance formulation across different structural discretizations, while also accommodating the external forces required by the
locomotion models in Sec.~\ref{sec:robots}.

\subsection{Harmonic Balance Formulation}
\label{sec:hbm_formulation}

The harmonic balance method is employed to
directly compute periodic steady-state
responses without performing long-duration
time integration.
For a prescribed excitation frequency
$\omega$, the forcing period is
$T_d=2\pi/\omega$.
To capture both forcing-periodic and
subharmonic responses, the response period
is defined as
\begin{equation}
    T_r=pT_d,
    \qquad
    \Omega=\frac{\omega}{p},
    \qquad
    \tau=\Omega t,
    \label{eq:method_period}
\end{equation}
where $p\in\mathbb{N}^{+}$ is the
subharmonic order. In particular,
$p=1$ represents forcing-periodic
responses, while $p=2$ allows
period-doubled responses.
The periodic generalized coordinates
are approximated using a truncated
Fourier series \cite{krack2019harmonic},
\begin{equation}
    \boldsymbol{q}_H(\tau)
    =
    \boldsymbol{q}_{\mathrm{ref}}
    +
    \boldsymbol{S}_q
    \Bigg[
    \boldsymbol{a}_0
    +
    \sum_{h=1}^{H}
    \big(
    \boldsymbol{a}_h\cos(h\tau)+
    \boldsymbol{b}_h\sin(h\tau)
    \big)
    \Bigg],
\label{eq:method_fourier}
\end{equation}
where $H$ is the retained harmonic order,
$\boldsymbol{q}_{\mathrm{ref}}$ is the
undeformed nodal configuration, held
fixed throughout, and
$\boldsymbol{S}_q$ is a constant
coordinate-scaling matrix.
The expansion is therefore not taken
about an equilibrium: any static or mean
deformation, such as a gravity-induced
sag, is carried by the zeroth harmonic
$\boldsymbol{a}_0$.
The vectors $\boldsymbol{a}_0$,
$\boldsymbol{a}_h$, and
$\boldsymbol{b}_h\in\mathbb{R}^{n}$ are the
unknown Fourier coefficients; there are
$2H+1$ of them.
These coefficients are collected into the
single unknown $\boldsymbol{z}\in\mathbb{R}^{n(2H+1)}$

\begin{equation}
    \boldsymbol{z}
    =
    \operatorname{vec}
    \left(
    \begin{bmatrix}
    \boldsymbol{a}_0 &
    \boldsymbol{a}_1 &
    \boldsymbol{b}_1 &
    \cdots &
    \boldsymbol{a}_H &
    \boldsymbol{b}_H
    \end{bmatrix}
    \right).
    \label{eq:method_coefficients}
\end{equation}
Differentiating with respect to time
through $\tau=\Omega t$ gives
\begin{equation}
    \dot{\boldsymbol{q}}_H=\Omega\,\boldsymbol{q}_H'(\tau),
    \qquad
    \ddot{\boldsymbol{q}}_H=\Omega^2\,\boldsymbol{q}_H''(\tau),
    \label{eq:method_fourier_derivatives}
\end{equation}
where dots denote derivatives with respect to time $t$, and primes denote
derivatives with respect to the phase variable $\tau$. In particular,
$\boldsymbol{q}_H'=\mathrm{d}\boldsymbol{q}_H/\mathrm{d}\tau$ and
$\boldsymbol{q}_H''=\mathrm{d}^2\boldsymbol{q}_H/\mathrm{d}\tau^2$.
The chain-rule factors $\Omega$ and $\Omega^2$ also appear in the
Jacobian in Eq.~\eqref{eq:method_hbm_jacobian}.
To evaluate the nonlinear forces, an
alternating frequency--time (AFT)
procedure is adopted. The reconstructed
periodic response is sampled at
$N_t$ equally spaced phases,
\begin{equation}
    \tau_k=\frac{2\pi k}{N_t},
    \qquad
    k=0,\ldots,N_t-1.
    \label{eq:method_aft_phases}
\end{equation}
At each sampling point, the equation-of-motion
residual is evaluated as
\begin{equation}
    \boldsymbol{r}_k
    =
    \boldsymbol{M}\ddot{\boldsymbol{q}}_H(\tau_k)
    +
    \boldsymbol{C}\dot{\boldsymbol{q}}_H(\tau_k)
    -
    \boldsymbol{F}
    \left(
    \boldsymbol{q}_H(\tau_k),
    \dot{\boldsymbol{q}}_H(\tau_k),p\tau_k
    \right).
    \label{eq:method_phase_residual}
\end{equation}
The physical excitation phase is
$\varphi=p\tau$, ensuring that the
applied magnetic field retains its
prescribed frequency $\omega$ even
when subharmonic responses are considered.
Introducing the Fourier basis
\begin{equation}
    \boldsymbol{\phi}(\tau)
    =
    \begin{bmatrix}
    1 &
    \cos\tau &
    \sin\tau &
    \cdots &
    \cos(H\tau) &
    \sin(H\tau)
    \end{bmatrix}^{\mathsf T},
    \label{eq:method_fourier_basis}
\end{equation}
the sampled basis matrix is defined by
$\boldsymbol{\Phi}_{k,:}
=\boldsymbol{\phi}^{\mathsf T}(\tau_k)$,
and its pseudo-inverse is
$\boldsymbol{W}=\boldsymbol{\Phi}^{+}$.
Collecting the sampled residuals into
$\boldsymbol{\mathcal R}_t
=[\boldsymbol{r}_0,\ldots,
\boldsymbol{r}_{N_t-1}]$,
the HBM equations are obtained by
projecting the residual onto the
retained Fourier basis,
\begin{equation}
    \boldsymbol{R}(\boldsymbol{z},\omega)
    =
    \operatorname{vec}
    \left(
    \boldsymbol{\mathcal R}_t
    \boldsymbol{W}^{\mathsf T}
    \right)
    =
    \boldsymbol{0}.
    \label{eq:method_hbm_residual}
\end{equation}
The resulting nonlinear system contains
$n(2H+1)$ equations for the same number
of Fourier coefficients.
A consistent HBM Jacobian is constructed from the configuration and velocity tangents $\boldsymbol{K}_q$ and $\boldsymbol{K}_v$ supplied by the force interface. Its complete $(a,b)$ block is \cite{detroux2015harmonic,tang2020harmonic}
\begin{equation}
    \boldsymbol{J}_{ab}
    =
    \sum_{k=0}^{N_t-1} W_{ak}
    \Big[
    \Omega^2\boldsymbol{M}
    \phi_b''(\tau_k)
    +
    \Omega\boldsymbol{C}
    \phi_b'(\tau_k)-
    \boldsymbol{K}_{q,k}
    \phi_b(\tau_k)-
    \Omega\boldsymbol{K}_{v,k}
    \phi_b'(\tau_k)
    \Big]\boldsymbol{S}_q,
\label{eq:method_hbm_jacobian}
\end{equation}
where
$\boldsymbol{K}_{q,k}=\boldsymbol{K}_q(\boldsymbol{q}_H,\dot{\boldsymbol q}_H,p\tau_k)$ and $\boldsymbol{K}_{v,k}=\boldsymbol{K}_v(\boldsymbol{q}_H,\dot{\boldsymbol q}_H,p\tau_k)$, and $\phi_b$ denotes the $b$-th
Fourier basis function.
Thus, the DDG-based force and tangent
operators can be directly incorporated
into HBM through the AFT procedure,
without requiring an explicit Fourier
expansion of the nonlinear internal forces.
The harmonic order and sampling number
are selected to ensure convergence of
the computed periodic responses.

\subsection{Nonlinear Continuation}
\label{sec:newton_continuation}

At a prescribed excitation frequency,
the nonlinear HBM equations are solved
using a damped Newton--Raphson method,
\begin{equation}
    \boldsymbol{J}_z
    \Delta\boldsymbol{z}^{(j)}
    =
    -\boldsymbol{R}
    (\boldsymbol{z}^{(j)},\omega),
    \qquad
    \boldsymbol{J}_z
    =
    \frac{\partial\boldsymbol{R}}
    {\partial\boldsymbol{z}},
    \label{eq:method_newton_linear_system}
\end{equation}
with the iterative update
\begin{equation}
    \boldsymbol{z}^{(j+1)}
    =
    \boldsymbol{z}^{(j)}
    +
    \alpha_j\Delta\boldsymbol{z}^{(j)},
    \label{eq:method_newton}
\end{equation}
where $\alpha_j\in(0,1]$ is a
step-length parameter selected to
improve convergence.
To trace nonlinear frequency-response
branches, including those containing
turning points, a pseudo-arclength
continuation method is employed.
Introducing the scaled continuation
variable
\begin{equation}
    \boldsymbol{y}
    =
    \begin{bmatrix}
    \boldsymbol{z}\\
    s_{\omega}\omega
    \end{bmatrix},
    \label{eq:method_continuation_variable}
\end{equation}
where $s_{\omega}$ is a frequency
scaling factor, the augmented system is
\begin{equation}
    \begin{bmatrix}
    \boldsymbol{R}(\boldsymbol{z},\omega)\\
    \boldsymbol{t}^{\mathsf T}
    (\boldsymbol{y}-\boldsymbol{y}^{\mathrm p})
    \end{bmatrix}
    =
    \boldsymbol{0},
    \label{eq:method_arclength}
\end{equation}
where $\boldsymbol{y}^{\mathrm p}$
is the predicted solution and
$\boldsymbol{t}$ is the normalized
continuation tangent.
This procedure enables the frequency-response
branches to be followed through folds
where conventional frequency stepping
may fail.

\subsection{Floquet Stability Analysis}
\label{sec:floquet}
The stability of the computed periodic
solutions is assessed using Floquet theory.
For a periodic solution
$\boldsymbol{q}_{\star}(t)$
with response period $T_r$, introducing
a small perturbation
$\delta\boldsymbol{q}(t)$
and linearizing the equations of motion
gives
\begin{equation}
    \boldsymbol{M}
    \delta\ddot{\boldsymbol{q}}
    +
    \left[\boldsymbol{C}-\boldsymbol{K}_v(t)\right]
    \delta\dot{\boldsymbol{q}}
    -
    \boldsymbol{K}_q(t)
    \delta\boldsymbol{q}
    =
    \boldsymbol{0},
    \label{eq:method_variational}
\end{equation}
where $\boldsymbol{K}_q(t)$ and $\boldsymbol{K}_v(t)$ are evaluated along $(\boldsymbol{q}_{\star}(t),\dot{\boldsymbol{q}}_{\star}(t),\omega t)$. Thus, velocity-dependent drag or friction enters the variational damping through $\boldsymbol{C}-\boldsymbol{K}_v(t)$.
Defining the perturbation state
$\delta\boldsymbol{\xi}
=
[\delta\boldsymbol{q},
\delta\dot{\boldsymbol{q}}]
^{\mathsf T}$,
the variational equation becomes
\begin{equation}
    \delta\dot{\boldsymbol{\xi}}
    =
    \mathcal{A}(t)
    \delta\boldsymbol{\xi},
    \label{eq:method_first_order_variational}
\end{equation}
with
\begin{equation}
    \mathcal{A}(t)
    =
    \begin{bmatrix}
    \boldsymbol{0} && \boldsymbol{I}\\
    \boldsymbol{M}^{-1}\boldsymbol{K}_q(t)
    &&
     -\boldsymbol{M}^{-1}\left[\boldsymbol{C}-\boldsymbol{K}_v(t)\right]
    \end{bmatrix}.
    \label{eq:method_state_matrix}
\end{equation}
The fundamental matrix is obtained by integrating
\begin{equation}
    \dot{\boldsymbol{\Psi}}(t)
    =
    \mathcal{A}(t)
    \boldsymbol{\Psi}(t),
    \qquad
    \boldsymbol{\Psi}(0)
    =
    \boldsymbol{I},
    \label{eq:method_fundamental_matrix}
\end{equation}
over one response period.
%
It is propagated with an exponential (Magnus) integrator on $N_s$ substeps of size $h_s=T_r/N_s$ \cite{blanes2009magnus}.
For each model, $N_s$ was refined until the stability classification and the type of the critical multiplier no longer changed. 
The eigenvalues of the monodromy matrix
$\boldsymbol{\Psi}(T_r)$
are the Floquet multipliers \cite{cameron1989alternating},
\begin{equation}
    \{\mu_j\}
    =
    \operatorname{eig}
    \left(
    \boldsymbol{\Psi}(T_r)
    \right).
    \label{eq:method_monodromy}
\end{equation}
The periodic solution is asymptotically
stable if all Floquet multipliers lie
strictly inside the unit circle,
\begin{equation}
    \rho=\max_j|\mu_j|<1,
    \label{eq:method_spectral_radius}
\end{equation}
and unstable if any multiplier lies
outside the unit circle. The limiting
case $\rho=1$ requires further analysis.
In particular, a period-doubling
instability of a forcing-periodic
solution is associated with a real
Floquet multiplier crossing the
unit circle through $-1$.
The combination of HBM, numerical
continuation, and Floquet analysis
therefore enables the computation
of nonlinear periodic responses
and the characterization of their
stability and bifurcations.
The implemented force tangents and the assembled HBM Jacobian were verified against centred finite-difference directional derivatives.


\section{Magnetic flexible structures}
\label{sec:structure}

The proposed computational framework is examined through four representative examples: a planar magnetic rod, a spatial helical magnetic rod, a magnetic plate, and a 2D continuum joint. These examples cover different structural dimensionalities, deformation mechanisms, and nonlinear dynamic responses, allowing the applicability of the HBM formulation to different spatial discretizations to be assessed. 
Figures~\ref{fig:rod}--\ref{fig:joint} follow a common layout: (a) geometry, boundary conditions, and magnetic actuation; (b) representative deformed configurations; (c) harmonic convergence; (d) frequency-response branches and their Floquet stability; and (e) comparison of the HBM reconstruction with independent time-domain integration.
Damping uses Rayleigh damping, $\boldsymbol{C} = \alpha_R\boldsymbol{M} +  \beta_R\boldsymbol{K}_0$, where $\boldsymbol{K}_0$ is the tangential stiffness matrix at the initial stress-free configuration.
Table 1 summarizes the spatial discretization size, the settings used to compute periodic responses and assess their Floquet stability, and the main nonlinear features observed in each of the four structural examples.
Numerical values are given with each example.

Unless otherwise specified, the response amplitude $A$ is half the peak-to-peak displacement of the monitored degree of freedom, and $\rho$ is the spectral radius of the Floquet multipliers; $\rho<1$ and $\rho>1$ indicate asymptotically stable and unstable responses, respectively.
The monitored quantity in panels (c) and (e) of Figs.~\ref{fig:rod}--\ref{fig:joint}, and the quantity whose amplitude $A$ is plotted in panel (d), is the displacement $d$ of the measured point $P$ marked in panel (a) from its position in the
reference configuration,
\begin{equation}
    d_{\alpha} (t)=q_{\alpha}^{(P)}(t)-q_{\alpha}^{(P),\mathrm{ref}},
    \qquad \alpha=x,y,z ,
    \label{eq:disp_mon}
\end{equation}
where the component or components plotted are identified in each legend, so that $d_\alpha=0$ in the
undeformed state and $A$ is half the peak-to-peak range of the plotted component over one period.
The same displacement quantifies harmonic convergence. Let $\mathbf{d}(t)$
denote the displacement of Eq.~\eqref{eq:disp_mon} at the measured point,
let $\mathbf{d}_H(t)$ be that displacement reconstructed from the
harmonic-balance solution of order $H$, and let $\mathbf{d}_{\mathrm{ref}}(t)$ be
the same displacement taken from the reference solution, computed at the higher
order $H_{\mathrm{ref}}$ at the same excitation frequency and on the same
solution branch. With $\overline{\mathbf{d}}_{\mathrm{ref}}$ the mean of
$\mathbf{d}_{\mathrm{ref}}$ over one response period, the harmonic-order error is
\begin{equation}
E_H=\frac{\max_t\lVert\mathbf{d}_H(t)-\mathbf{d}_{\mathrm{ref}}(t)\rVert_2}
{\max_t\lVert\mathbf{d}_{\mathrm{ref}}(t)-\overline{\mathbf{d}}_{\mathrm{ref}}\rVert_2},
\label{eq:EH}
\end{equation}
the pointwise worst case over one period, normalised by the excursion of the
reference about its own mean, so that a static offset of the response does not
enter. Each $d_H$ is obtained by independently solving the HBM equations
at harmonic order $H$, using the truncated higher-order reference
solution only as the initial guess for Newton iterations. The reference order $H_{\mathrm{ref}}$ is stated
with each case. No threshold is imposed on $E_H$: the
order adopted in each case is the one required by the Floquet criterion
$E_\rho\le10^{-3}$ (Sec.~\ref{sec:floquet_h_convergence}), which was at least as demanding as waveform reconstruction in every case.

\begin{table}[htbp]
    \centering
        \caption{Computational settings and main nonlinear features of the four cases. $n$ is the number of independent degrees of freedom, $H$ the adopted harmonic order, $N_t$ the number of AFT samples per response period, $N_s$ the number of Magnus substeps per response period used in the Floquet analysis, and $p$ the subharmonic order.}
    \label{tab:results_summary}

    \begin{tabular}{@{}l c c c c c p{0.32\linewidth}@{}}
        \hline
        Case & $n$ & $H$ & $N_t$ & $N_s$ & $p$ & Main nonlinear feature \\
        \hline
        Planar magnetic rod & 18 & 15 & 121 & 8192 & 1 & Primary resonance; two folds \\
        Spatial helical magnetic rod & 156 & 40 & 321 & 10272 & 1, 2 & Four period-doubling points; stable $2T$ branch \\
        Magnetic plate & 231 & 16 & 129 & 2064 & 1 & Coexisting branches; two folds and a narrow fold pair \\
        2D continuum joint & 816 & 56 & 449 & 1600 & 1 & Large rotation; two folds and three coexisting branches \\
        \hline
    \end{tabular}
    \end{table}

\subsection{Planar Magnetic Rod}

\begin{figure}[t]
\centering
\includegraphics[width=\textwidth]{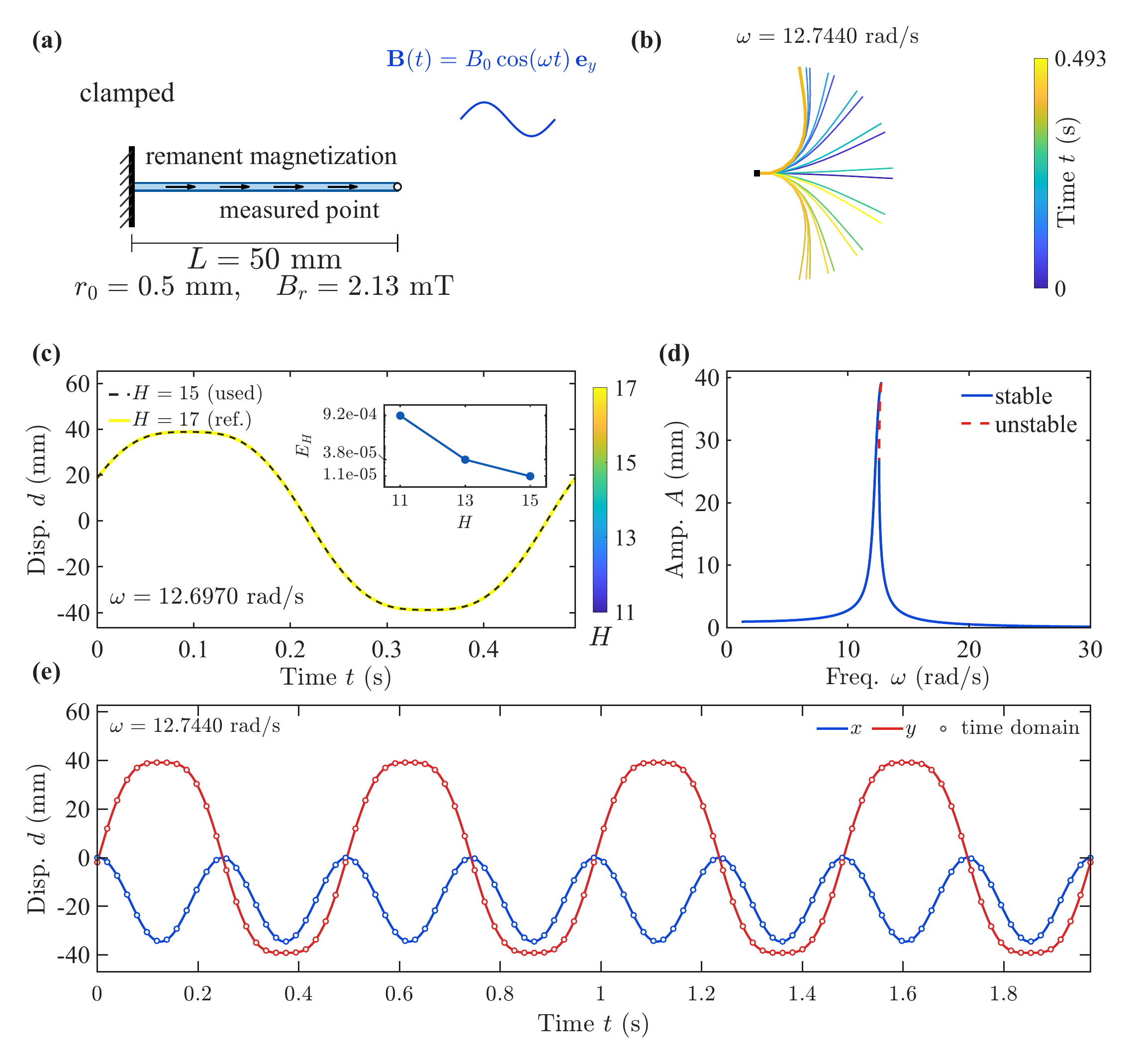}
\caption{Nonlinear periodic response of a planar magnetic rod.
(a) Geometry and magnetic actuation of a clamped rod with length $L = 50$~mm
and radius $r_0 = 0.5$~mm, driven by a spatially uniform transverse field.
(b) Deformed configurations over one forcing period at $\omega = 12.7440$~rad/s.
(c) Harmonic convergence of the tip displacement for $H = 11$, 13, 15, and 17,
each
order solved independently, with the error $E_H$ with respect to $H = 17$
shown in the inset.
(d) Frequency-response curve obtained by pseudo-arclength continuation, where
solid blue and dashed red curves represent stable and unstable solutions,
respectively. (e) Comparison of HBM reconstruction (lines) and time-domain
integration (circles) for the axial and transverse tip displacements.}
\label{fig:rod}
\end{figure}

We first consider a planar magnetic rod undergoing large-amplitude bending
under periodic magnetic excitation. As shown in Fig.~\ref{fig:rod}(a), the rod has a
length $L = 50$~mm and a circular cross-section of radius $r_0 = 0.5$~mm.
The material parameters are $E = 1$~MPa and $\rho_m = 1000$~kg/m$^3$. The rod
is clamped at one end and carries a uniform remanent magnetization along the
reference axial direction,
where $B_r = 2.13$~~mT. The excitation is prescribed through a spatially uniform
transverse field that alternates in time, $\mathbf{B}_{a}(t) = B_0\cos(\omega t)\,\mathbf{e}_y $, $B_0 = 1\ \mathrm{mT}$.
The damping coefficients are $\alpha_R = 0.15$, $\beta_R = 0$, and  gravity is omitted ($g = 0$).
The model uses $10$ edges and $11$ nodes ($n = 18$), and the adopted HBM discretization is $H = 15$ with $N_t = 121$ AFT samples per response period.
Its first natural frequency is $\omega_1 = 12.298$~rad/s.
At $\omega=12.7440$~rad/s, the rod sweeps an asymmetric fan of
strongly bent shapes. The transverse tip displacement reaches
$39.12$~mm, or $0.782L$ (Fig.~\ref{fig:rod}b).
To check how well the harmonic expansion resolves this large-amplitude
motion, we compare independently solved waveforms at
$\omega=12.6970$~rad/s on the same branch. Relative to $H=17$, the
waveform error decreases from $9.2\times10^{-4}$ at $H=11$ to
$3.8\times10^{-5}$ at $H=13$ and $1.1\times10^{-5}$ at $H=15$
(Fig.~\ref{fig:rod}c).

The frequency-response curve places these waveforms within a folded
primary resonance (Fig.~\ref{fig:rod}d). The two turning points occur
at approximately $12.569$~rad/s and $12.744$~rad/s, with amplitudes
$A=26.60$ and $39.11$~mm, respectively. Three periodic solutions coexist between the folds. Floquet analysis
at $H=15$ classifies the two outer branches as stable ($\rho<1$)
and the returning branch as unstable ($\rho>1$). Thus, the rod can
sustain two different stable response amplitudes at the same forcing
frequency, depending on its initial state. On the returning branch,
small perturbations can grow from one forcing period to the next.
The spectral radius on this branch peaks at $\rho=1.053$ at
$\omega=12.636$~rad/s, where $A=35.93$~mm.

Returning to the large-amplitude motion at $\omega=12.7440$~rad/s,
we compare HBM and time-domain integration over four forcing periods
(Fig.~\ref{fig:rod}e). The response amplitudes $A$ differ by
$0.0065$~mm ($0.017\%$). The HBM transverse tip displacement has a
fundamental amplitude of $43.40$~mm and a third-harmonic amplitude of
$4.12$~mm. Its waveform exhibits short plateaus near $\pm39.12$~mm.
The axial displacement oscillates at twice the forcing frequency
about a mean of $-17.38$~mm, with a second-harmonic amplitude of
$17.17$~mm. Its range, from $-34.49$~mm to zero, is consistent with
the foreshortening of a nearly inextensible bent rod.


\subsection{Spatial Magnetic Helix}

\label{sec:results_helix}
\begin{figure}[t]
    \centering
    \includegraphics[width=1.0\linewidth]
    {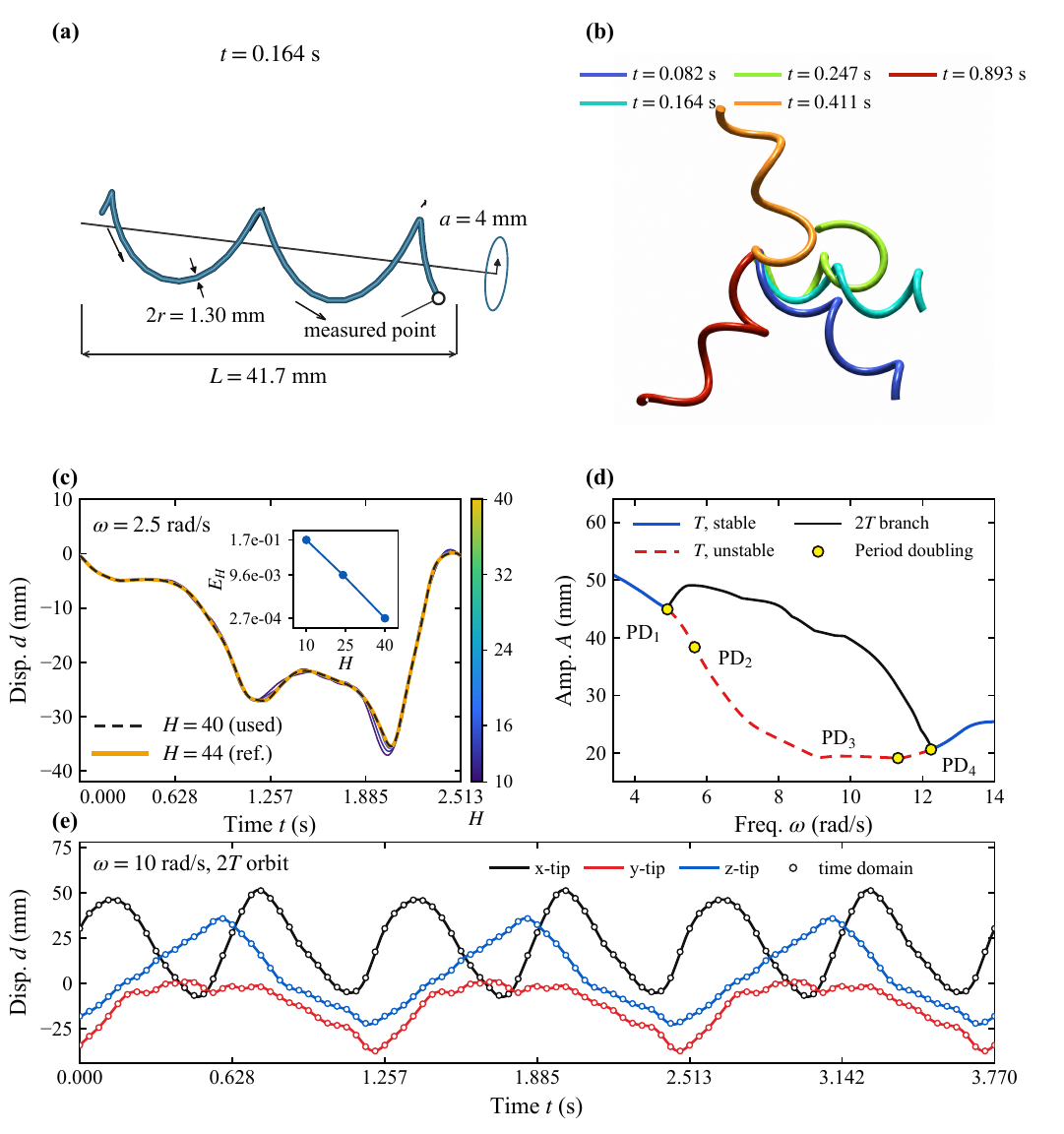}
    \caption{
    Nonlinear dynamics of a spatial helical magnetic rod.
    (a) Geometry and magnetic actuation of a helical
    rod with $2.5$ turns, helix radius $a=4$~mm,
    and axial length $L=41.7$~mm.
    (b) Representative configurations illustrating
    the coupled bending and twisting deformation.
    (c) Harmonic convergence of the tip displacement
    at $\omega=2.5$~rad/s for
    $H=10$--$44$.
    (d) Frequency-response branches showing
    stable and unstable $T$-periodic solutions,
    the $2T$-periodic branch, and the four
    period-doubling points $\mathrm{PD}_1$--$\mathrm{PD}_4$.
    (e) Comparison between HBM and time-domain
    integration for the period-doubled response
    at $\omega=10$~rad/s.
    }
    \label{fig:helix}
\end{figure}

The planar rod’s coexisting responses repeat every forcing period. In the spatial helical rod, out-of-plane
bending and twist accompany a response that repeats every two forcing periods.
It consists of $2.5$ turns with helix radius $a=4$~mm, axial length $L=41.7$~mm, and wire radius $r=0.65$~mm (Fig.~\ref{fig:helix}a); the centerline arc length is $L_s=75.4$~mm, and it is $L_s$ rather than $L$ that bounds the tip excursion.
The discretization uses $40$ edges and $41$ nodes, with three translations per node and one twist angle per edge ($n=156$).
The material parameters are $E=0.2$~MPa, $\nu=0.49$, and $\rho_{\mathrm{m}}=1200$~kg/m$^3$; the remanence follows the tangent ($B_r=80$~mT), the excitation is $\boldsymbol{B}_a=B_0\cos(\omega t)\boldsymbol{e}_x$ with $B_0=2$~mT, $\alpha_R=10$, $\beta_R=0$.
Gravity is again omitted in this example ($g=0$). 
The adopted HBM discretization is $H=40$ with $N_t=321$ AFT samples per response period, and the first natural frequency obtained from the linearized discrete model is $\omega_1=4.413$~rad/s. The Bishop frame is rebuilt at every AFT sample from the current configuration and fixed reference data, so the twist force and its tangent depend only on the current state rather than on the evaluation history.

At $\omega=2.5$~rad/s, the tip motion combines bending and twist and is strongly non-sinusoidal, with several extrema per period (Figs.~\ref{fig:helix}b and~\ref{fig:helix}c). The error relative to $H=44$ decreases from $1.7\times10^{-1}$ at
$H=10$ to $2.7\times10^{-4}$ at $H=40$, thus $H=40$ is adopted.
As the forcing frequency varies, the continuation reveals a change
in the repetition period. The $T$-periodic branch loses stability at $4.902$~rad/s when a real
Floquet multiplier crosses $-1$, and regains stability at
$12.233$~rad/s (Fig.~\ref{fig:helix}d). Two further crossings at
$5.660$ and $11.313$~rad/s give four period-doubling points,
$\mathrm{PD}_1$--$\mathrm{PD}_4$. On the $T$-periodic branch, $\rho>1$ throughout the interval
$4.902<\omega<12.233$~rad/s and reaches a maximum of
$\rho\approx11.9$ near $\omega=6.9$~rad/s.

The $2T$ branch emerges at $\mathrm{PD}_1$, reaches an amplitude
of $49.1$~mm near $5.55$~rad/s, and rejoins the $T$-periodic branch
at $\mathrm{PD}_4$. At all computed interior points on the $2T$
branch, $\rho$ remained below unity, with a maximum of $0.9989$.
These points were therefore classified as stable.

To illustrate this two-cycle motion in the time domain, we select
the $2T$ orbit at $\omega=10$~rad/s (Fig.~\ref{fig:helix}e).
Time integration reproduces the alternation between successive
forcing cycles over three $2T$ response periods. The maximum tip
deviation is $0.51$~mm ($1.3\%$ of the tip oscillation amplitude),
with an RMS deviation of $0.30$~mm. Over these three response
periods, the deviation shows no growth from one period to the
next, and the trajectory shows no drift toward the $T$-periodic
solution.
 
\subsection{Magnetic Plate}

\label{sec:results_shell}
\begin{figure}[t]
    \centering
    \includegraphics[width=1.0\linewidth]
    {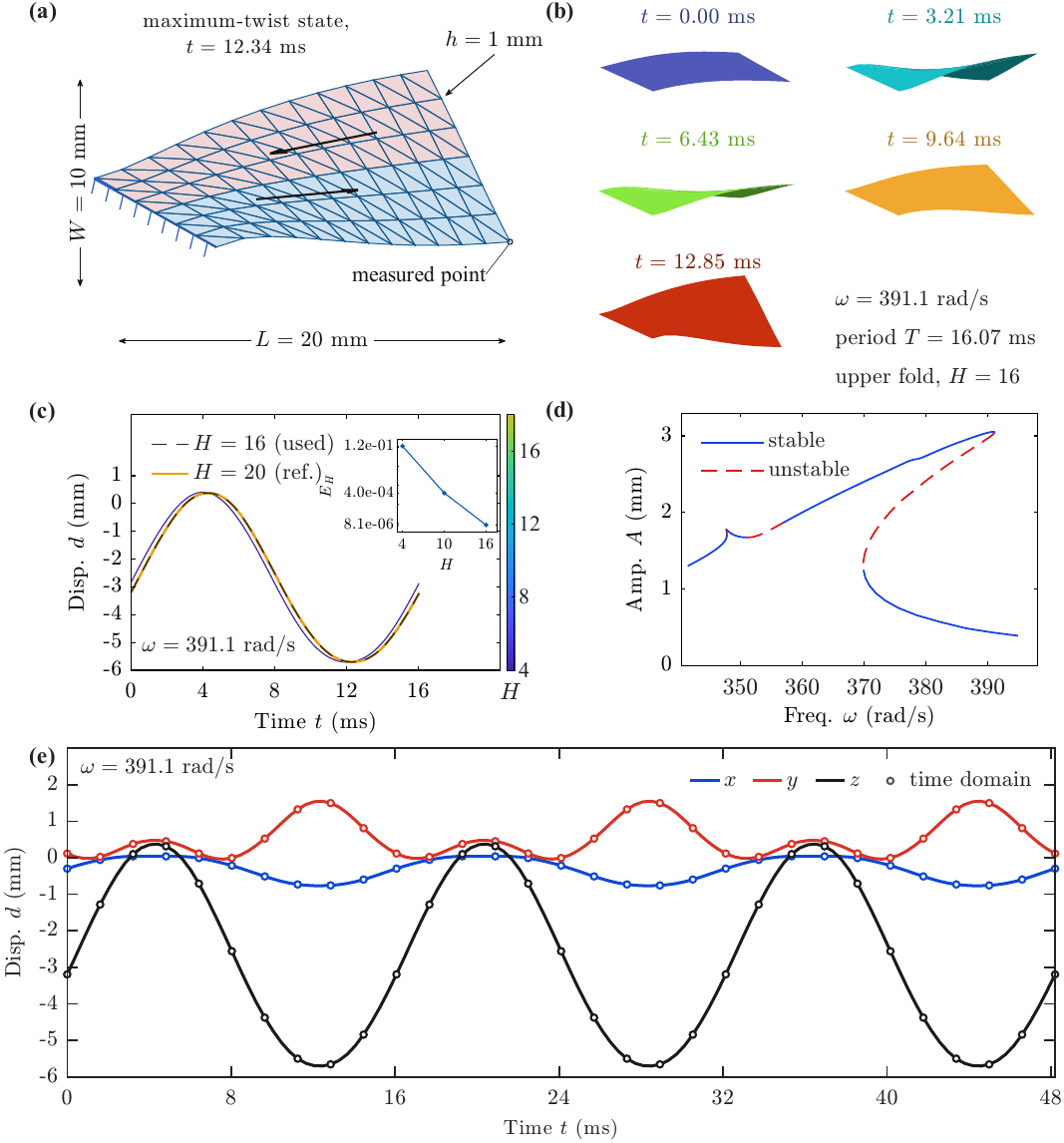}
    \caption{
    Nonlinear periodic response of a magnetic plate.
    (a) Geometry, anti-symmetric magnetization,
    and representative configuration at maximum twist.
    (b) Deformed configurations over one forcing period
    at $\omega=391.1$~rad/s.
    (c) Harmonic convergence of the out-of-plane
    corner displacement for $H=4$--$20$.
    (d) Frequency-response curve showing coexisting
    periodic solutions and fold bifurcations.
    Stable and unstable branches are indicated
    by solid blue and dashed red curves, respectively.
    (e) Comparison between HBM and time-domain
    integration for the corner displacement
    over three forcing periods.
    }
    \label{fig:shell}
\end{figure}

The helical rod illustrates how bending and twist interact in a
slender structure. We now examine twisting in a magnetic plate,
whose deformation is described over a two-dimensional midsurface. A $20\times10\times1$~mm plate is clamped along one short edge and free on the other three (Fig.~\ref{fig:shell}a). 
Its thickness ratio is $h/L=0.05$, placing this example near the practical boundary of the thin-plate idealization; the result should therefore be interpreted as a geometrically nonlinear plate benchmark rather than an asymptotically slender shell.
Its in-plane remanence is anti-symmetric about the midline ($+x$ and $-x$, $B_r=80$~mT), so a normal field $\boldsymbol{B}_{a}=B_0\cos(\omega t)\boldsymbol{e}_z$ with $B_0=1.5$~mT exerts opposite moments on the two halves and drives twisting.
The model has $91$ nodes, $144$ triangular elements, and $n=231$; the energy combines a St.\ Venant--Kirchhoff membrane term with a mid-edge bending term.
The material parameters are $E=1$~MPa, $\nu=0.3$, and $\rho_{\mathrm{m}}=1200$~kg/m$^3$, and $\alpha_R=10$, $\beta_R=0$.
Gravity acts in the $-z$ direction with $g=9.81$~m/s$^2$. The adopted HBM discretization is $H=16$ with $N_t=129$ AFT samples per response period.
Linearization about the gravity-sagged equilibrium gives the first natural frequency $\omega_1=83.156$~rad/s; the twisting mode targeted by the magnetic loading is the second mode at $348.836$~rad/s.

At $\omega=391.1$~rad/s ($T=16.07$~ms), the plate alternates between a twisted saddle and a nearly flat state, with a maximum twist of $37.6^\circ$ (Figs.~\ref{fig:shell}a and~\ref{fig:shell}b).
The corner displacement is strongly asymmetric, ranging from $-5.7$~mm to $+0.4$~mm (Fig.~\ref{fig:shell}c).  To check how well the harmonic
expansion resolves this waveform, we compare it with the $H=20$
reference. The error falls from $1.2\times10^{-1}$ at $H=4$ to
$8.1\times10^{-6}$ at $H=16$.
The frequency-response curve places this large-amplitude motion near
the upper fold of a region with three coexisting periodic solutions
(Fig.~\ref{fig:shell}d). The two folds occur at $369.91$~rad/s and
$391.10$~rad/s, with amplitudes of $1.25$ and $3.04$~mm, respectively.
The two outer branches are stable, while the intermediate branch is
unstable over $370.1$~rad/s$ <\omega<$ $391.1$~rad/s. On this intermediate
branch, the spectral radius peaks at $\rho=1.161$ at
$\omega=378.0$~rad/s. A second fold pair at $347.66$~rad/s and
$347.82$~rad/s forms a much narrower loop. Its intermediate branch
is also unstable, with $\rho$ ranging from $1.003$ to $1.009$ and
peaking at $\omega=347.75$~rad/s.

Returning to the upper fold of the principal resonance, we compare
HBM and time-domain integration over three forcing periods
(Fig.~\ref{fig:shell}e). The two methods give out-of-plane corner
amplitudes of $3.0391$~mm and $3.0358$~mm, respectively. The in-plane
components are an order of magnitude smaller and oscillate at twice
the forcing frequency, consistent with quadratic coupling between
twist and in-plane displacement.

\subsection{2D Continuum Joint}

\label{sec:results_joint}
\begin{figure}[t]
    \centering
    \includegraphics[width=1.0\linewidth]
    {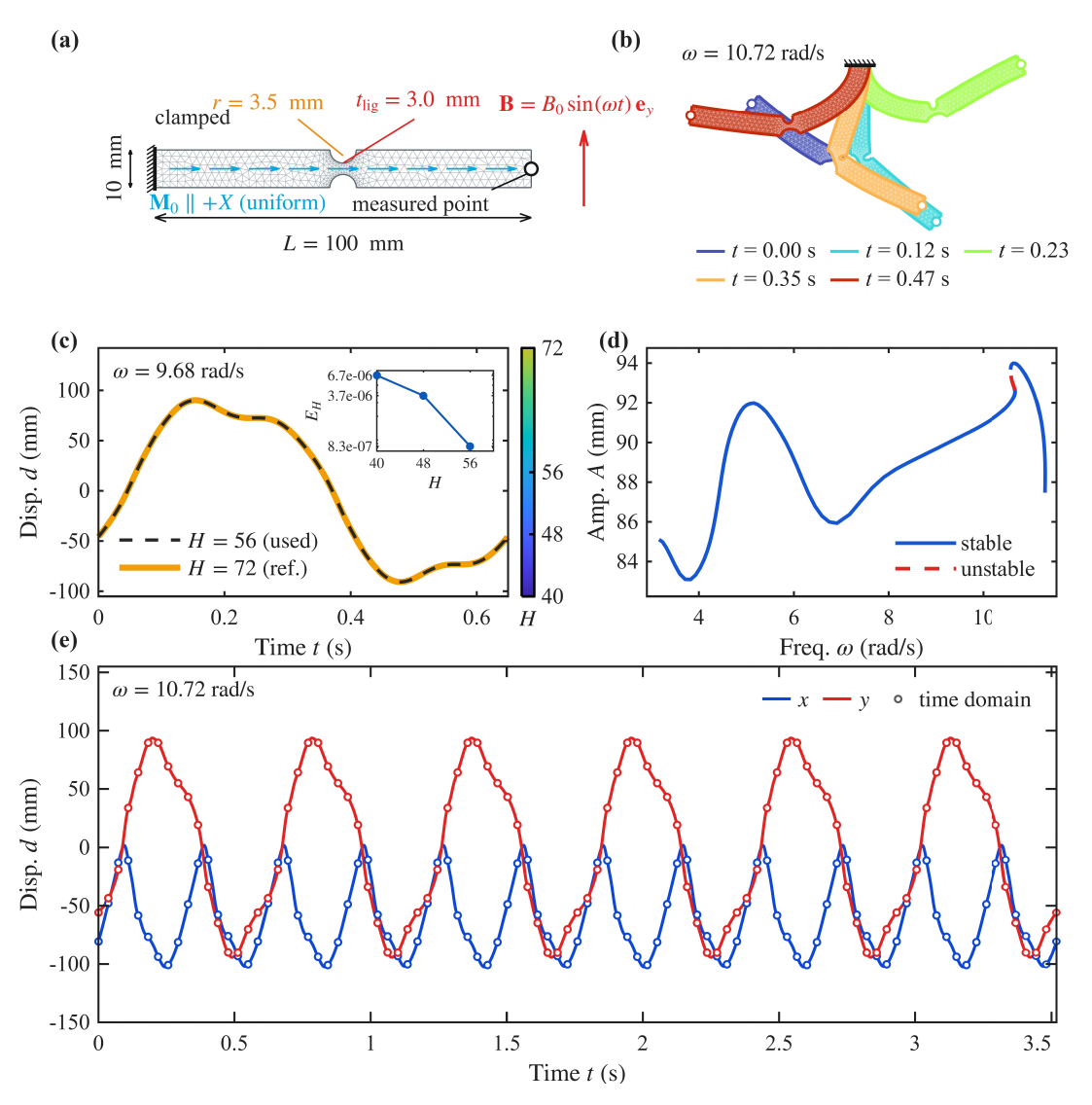}
    \caption{
    Nonlinear response of a magnetically actuated
    2D continuum joint.
    (a) Geometry and magnetic actuation of a
    notched strip, with the notches forming
    a compliant joint.
    (b) Deformed configurations at
    $\omega=10.72$~rad/s.
    (c) Harmonic convergence of the free-end
    displacement at $\omega=9.68$~rad/s
    for $H=40$, $48$, $56$, and $72$.
    (d) Frequency-response curve showing
     the free-end amplitude and
    the two fold points.
    (e) Comparison of HBM and time-domain
    solutions at $\omega=10.72$~rad/s
    over six forcing periods.
    }
    \label{fig:joint}
\end{figure}

The magnetic plate deforms across its midsurface. In the 2D continuum
joint, two notches concentrate deformation in a narrow ligament,
allowing the free half to undergo large rotation. The joint is a $100\times10\times10$~mm strip that contains two symmetric semicircular notches ($r=3.5$~mm) that leave a $3.0$~mm ligament, and is clamped at one end (Fig.~\ref{fig:joint}a).
It is discretized into $672$ three-node triangular elements with $416$ nodes ($n=816$).
The material parameters are $E=0.1$~MPa, $\nu=0.3$, and $\rho_{\mathrm{m}}=1000$~kg/m$^3$; the remanence is uniform along $+x$ ($B_r=26.1$~mT), and the field is $\boldsymbol{B}_{a}=B_0\sin(\omega t)\boldsymbol{e}_y$ with $B_0=25$~mT.
The Rayleigh damping coefficients are $\alpha_R=7.817\times10^{-2}$
and $\beta_R=3.794\times10^{-5}$. Gravity is omitted ($g=0$).
The adopted HBM discretization is $H=56$ with $N_t=449$ AFT samples per response period. The first natural frequency is $f_1=1.283$~Hz, so $\omega_1=8.061$~rad/s.

At $\omega=10.72$~rad/s, the notched region acts as a compliant hinge
and the free half sweeps a large arc (Fig.~\ref{fig:joint}b). This
large rotation is also reflected in the shape of the displacement
waveform. At $\omega=9.68$~rad/s, the free-end displacement has a
pronounced shoulder and a trough near $-95$~mm. The waveforms for
$H=40$, $48$, $56$, and $72$ are indistinguishable in
Fig.~\ref{fig:joint}c. The waveform error at $H=56$ relative to $H=72$
is below $10^{-6}$.
The frequency-response curve reveals three coexisting periodic
solutions in a narrow interval between the folds at $10.583$ and
$10.672$~rad/s (Fig.~\ref{fig:joint}d). The two outer branches are
stable ($\rho<1$), while the intermediate branch is unstable
($\rho>1$). On the intermediate branch, the spectral radius peaks at
$\rho=1.32$ at $\omega=10.624$~rad/s.
Returning to the large-rotation response at $\omega=10.72$~rad/s,
the HBM and time-domain waveforms agree over six forcing periods
(Fig.~\ref{fig:joint}e). The agreement also extends to the axial
component, which oscillates at twice the forcing frequency about
a mean of $-60.1$~mm. Section~\ref{sec:floquet_h_convergence}
examines how the harmonic order needed to reproduce these waveforms
compares with that needed to classify their stability.

\begin{figure}[t]
    \centering
    \includegraphics[width=\linewidth]
    {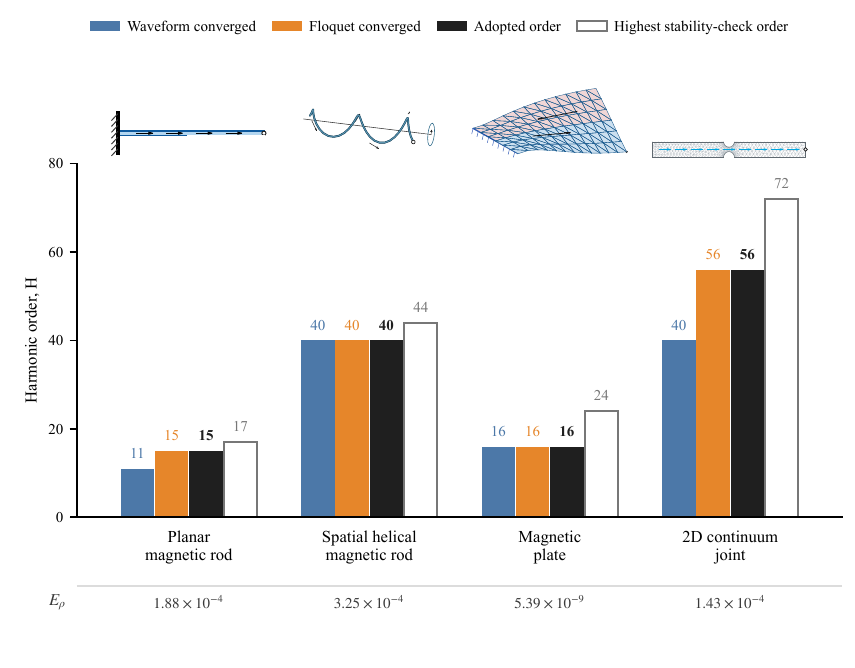}
    \caption{
    Harmonic orders required for waveform reconstruction and Floquet
    stability analysis. For two of the four models the Floquet analysis
    required a higher order than the waveform reconstruction; for the other
    two the waveform order proved sufficient, which could be established only
    by repeating the analysis at a higher order. The production analysis was
    run at the Floquet-converged order in every case, and the right-hand
    column gives $E_{\rho}$ between that order and the highest check order
    ($15/17$, $40/44$, $16/24$, and $56/72$ for the planar magnetic rod,
    spatial helical magnetic rod, magnetic plate, and 2D continuum joint,
    respectively).
    }
    \label{fig:harmonic_order_convergence}
\end{figure}

\subsection{Floquet discussion}
\label{sec:floquet_h_convergence}

Of the 226 planar-rod orbits sampled over $10$~rad/s $\leq\omega\leq15$~rad/s
and re-solved at $H=11$, 25 were classified as stable at $H=11$
and unstable at $H=15$. The waveform error of those same $H=11$
orbits was of order $10^{-3}$. They lay on the returning branch just
below the upper fold, over $12.6965$~rad/s$\leq\omega\leq12.7422$~rad/s.
At $H=11$, a cluster of complex multipliers controlled the
classification, with $\rho=0.964$--$0.994$. At $H=15$, a real
multiplier greater than $+1$ controlled the classification, with
$\rho=1.014$--$1.045$.

We therefore checked Floquet convergence separately from waveform
convergence at representative stable, unstable, and near-critical
solutions. The normalized spectral-radius error was defined as
\begin{equation}
E_{\rho}(H)=
\max_{\omega_i\in\mathcal{S}}
\frac{
\left|\rho_H(\omega_i)-\rho_{H_{\mathrm{ref}}}(\omega_i)\right|
}{
\max\left[1,\rho_{H_{\mathrm{ref}}}(\omega_i)\right]
},
\label{eq:rho_convergence_error}
\end{equation}
where $\mathcal{S}$ includes representative regular stable and
unstable solutions, fold points, and, where present, period-doubling
bifurcation points and $H_{\mathrm{ref}}$ is the higher reference
order. The Floquet result was considered converged when
$E_{\rho}\leq 10^{-3}$, i.e.\ when the normalized spectral radius
changed by less than $0.1\%$, and both the stability classification
and the type of the critical multiplier remained unchanged.
Throughout, the converged $N_s$ of each model, listed in
Table~\ref{tab:results_summary}, was held fixed across the
harmonic-order comparison, so that $E_{\rho}$ isolates the
harmonic-truncation error; these are the values used to evaluate
Eq.~\eqref{eq:rho_convergence_error} and generate
Fig.~\ref{fig:harmonic_order_convergence}.

Here the waveform-converged order is the lowest order at which the
response is indistinguishable from its reference in panel~(c) of the
corresponding figure (Figs.~\ref{fig:rod}--\ref{fig:joint}).
Figure~\ref{fig:harmonic_order_convergence} compares the waveform
and stability orders across the four cases. For the planar rod,
the order increased from $H=11$ for waveform reconstruction to
$H=15$ for stability analysis, with $H=17$ providing the higher-order
check. For the 2D continuum joint, the corresponding order increased
from $H=40$ to $H=56$, with $H=72$ providing the higher-order
verification. For the spatial helical magnetic rod and the magnetic
plate, these orders, $H=40$ and $H=16$, were already sufficient for
the final stability classification, but this conclusion required
higher-order checks at $H=44$ and $H=24$. In all four cases the
highest order computed lies above the adopted one, so the required
order is bracketed rather than assumed. These results demonstrate
that Floquet convergence must be verified independently and may require
a substantially higher harmonic order than waveform reconstruction.

\section{Magnetic soft robotics}
\label{sec:robots}
The structures in the preceding examples return to the same
configuration after each response period $T_r$, so that
$\boldsymbol{q}(t+T_r)=\boldsymbol{q}(t)$.
In swimming and crawling, the shape repeats after each cycle while
the body advances horizontally. The relative-periodic formulation
determines the mean locomotion speed $V$ together with the periodic
deformation.

For both gaits considered here, $p=1$, so $\Omega=\omega$ and
$T_r=T_d$ in Eq.~\eqref{eq:method_period}. With $\tau=\omega t$,
the laboratory-frame solution takes the form
\begin{equation}
\begin{aligned}
 \boldsymbol{q}_{\mathrm{lab}}(t)&=\boldsymbol{q}_{\mathrm{ref}}+\boldsymbol{p}_H(\tau)+Vt\,\boldsymbol{e}_x,\\
 \dot{\boldsymbol{q}}_{\mathrm{lab}}(t)&=\omega\boldsymbol{p}_H'(\tau)+V\boldsymbol{e}_x,\\
 \ddot{\boldsymbol{q}}_{\mathrm{lab}}(t)&=\omega^2\boldsymbol{p}_H''(\tau),
\end{aligned}
 \label{eq:relative_periodic}
\end{equation}
where $\boldsymbol{p}_H(\tau)=\boldsymbol{q}_H(\tau)-\boldsymbol{q}_{\mathrm{ref}}$ is the periodic part of the HBM reconstruction in Eq.~\eqref{eq:method_fourier} and the scalar drift $V$ is part of the nonlinear solution. Because all position-dependent forces are invariant under rigid horizontal translation, they are evaluated from the periodic representative $\boldsymbol{q}_{\mathrm{ref}}+\boldsymbol{p}_H$, whereas drag and friction use the full velocity in Eq.~\eqref{eq:relative_periodic}. The unknown vector is $\boldsymbol y=[\boldsymbol z_{\mathrm{keep}}^{\mathsf T},V]^{\mathsf T}$. To remove the translational null space, the horizontal zero-harmonic coefficient of one reference degree of freedom is fixed,
\begin{equation}
 \boldsymbol e_a^{\mathsf T}\boldsymbol a_0=0,
 \label{eq:relative_gauge}
\end{equation}
and $V$ is introduced as the corresponding unknown, while all physical balance equations are retained. The zero-harmonic horizontal balance,
\begin{equation}
 \boldsymbol e_x^{\mathsf T}\left\langle
 \boldsymbol C\dot{\boldsymbol q}_{\mathrm{lab}}-
 \boldsymbol F(\boldsymbol q_{\mathrm{ref}}+\boldsymbol p_H,\dot{\boldsymbol q}_{\mathrm{lab}},\varphi)
 \right\rangle_{T_d}=0,
 \qquad
 \langle\,\cdot\,\rangle_{T_d}=\frac{1}{T_d}\int_0^{T_d}(\cdot)\,\mathrm dt,
 \label{eq:mean_drift_balance}
\end{equation}
then determines the scalar mean drift $V$. No additional rotational or phase gauge is imposed.
One frequency-domain solve therefore delivers the steady gait and the mean locomotion speed together,
with no long transient to integrate away. The fluid drag and the frictional contact are evaluated
pointwise in the time domain and transformed back by the alternating frequency--time procedure,
through the force--tangent interface of Sec.~\ref{sec:methodology}. The two examples below convert a periodic shape change into net translation by anisotropic fluid drag and by frictional contact,
respectively. Floquet multipliers were not computed for these relative-periodic solutions; consequently,
this section makes no stability or bifurcation claim for either locomotion gait.

\subsection{Environmental Interaction Force}
\label{sec:robot_dissipation}
Anisotropic fluid drag and frictional contact are the environmental interaction forces in
this section, and in each example they are what convert a periodic shape change into net translation.
Both are regularized so that the force and its velocity tangent stay smooth through a reversal, as the
AFT sampling and the Newton iteration require.
The regularization half-widths, and all other numerical values, are given with the parameters of each example below.

The fluid drag is anisotropic, evaluated per element and lumped onto its two end nodes based on the resistive force theory \cite{johnson1979flagellar}.
For element $e$ of current length $\ell_e$, unit tangent $\boldsymbol t_e$, unit normal
$\boldsymbol n_e$ and projected area $A_e=2r_0\ell_e$, let $\boldsymbol v_a$ be the velocity of endpoint
$a\in\{1,2\}$ and $v_{t,a}=\boldsymbol t_e^{\mathsf T}\boldsymbol v_a$,
$v_{n,a}=\boldsymbol n_e^{\mathsf T}\boldsymbol v_a$. The smooth signed quadratic function is
\begin{equation}
 g_{\varepsilon}(v)=v\sqrt{v^2+\varepsilon_v^2},
 \label{eq:drag_smoothing}
\end{equation}
and the lumped endpoint force used in the AFT residual is
\begin{equation}
 \boldsymbol f^{\mathrm{drag}}_{e,a}
 =-\frac{\rho_f A_e}{4}
 \left[C_t g_{\varepsilon}(v_{t,a})\boldsymbol t_e
 +C_n g_{\varepsilon}(v_{n,a})\boldsymbol n_e\right].
 \label{eq:anisotropic_drag}
\end{equation}
Here $\rho_f$ is the fluid density and $C_t$ and $C_n$ are the tangential and normal drag
coefficients, and the factor $1/4$ combines the conventional quadratic-drag factor $1/2$ with equal
lumping to the two end nodes. The global drag is obtained by nodal assembly. Its configuration and velocity tangents are evaluated
by centred element-level finite differences and supplied as $\boldsymbol K_q$ and $\boldsymbol K_v$ to the
HBM Jacobian; because the drag tangents are evaluated numerically, they affect only the convergence rate of
the Newton iteration, not the residual or the converged solution.

The ground is represented by an incremental potential method logarithmic barrier of stiffness $K_c$ that is active within a gap $\bar D$, with regularized Coulomb friction along the ground tangent \cite{li2020incremental}.
For a leg-tip gap $D$, the barrier potential is
$\psi_c(D)=-K_c(D-\bar D)^2\ln(D/\bar D)$ for $0<D\le\bar D$ and zero otherwise, so the upward normal
force is
\begin{equation}
 \boldsymbol f_n =
 \begin{cases}
 K_c\left[2(D-\bar D)\ln\!\left(\frac{D}{\bar D}\right)
 +\frac{(D-\bar D)^2}{D}\right] \boldsymbol e_y, & 0<D\le\bar D,\\
 \mathbf{0}, & D>\bar D,
 \end{cases}
 \label{eq:ipc_contact}
\end{equation}
and the regularized tangential force is
\begin{equation}
 \boldsymbol f_t=-\mu_k N(D)\tanh\!\left(\frac{v_t}{\varepsilon_v}\right)\boldsymbol e_x,
 \label{eq:regularized_friction}
\end{equation}
where $v_t$ is the tangential slip velocity of the tip, $\mu_k$ the kinetic friction coefficient and
$\varepsilon_v$ the regularization half-width. This smooth law approaches a Coulomb direction switch
but is not an exact stick--slip complementarity law.
The contact and friction contributions,
together with their configuration and velocity tangents
$\partial\boldsymbol f_c/\partial\boldsymbol q$ and $\partial\boldsymbol f_c/\partial\dot{\boldsymbol q}$,
enter the same sampled residual and Jacobian as the remaining forces; contact is inactive for $D>\bar D$.

\begin{table}[t]
\centering
\caption{Discretization and verification of the two locomotion examples. The harmonic-order row gives
the change in mean speed over the last refinement step; the time-domain rows compare the
harmonic-balance solution with an independent integration of the same semi-discrete equations at the
same regularization parameters.}
\label{tab:robot_verification}
\begin{tabular}{@{}l c c@{}}
\hline
 & Swimming rod & Crawling robot \\
\hline
Degrees of freedom $n$ & 79 & 338 \\
$H$ / $n_h$ / $N_t$ & 13 / 27 / 55 & 50/ 101 / 401 \\
Unknowns & 2133 & 34138 \\
$\Delta V$ over the last $H$ step & $1.3\times10^{-5}$~m/s & \(1.2\times10^{-7}\,\mathrm{m/s}\)\\
Mean speed, harmonic balance & 0.19558~m/s & 26.33~mm/s \\
Mean speed, time domain & 0.19534~m/s & 26.36~mm/s \\
Difference & 0.12\% & 0.11\% \\

Probe peak-to-peak, $u_x$ / $u_y$ & 17.45 / 50.06~mm & 2.49 / 0.263~mm \\
RMS agreement, $u_x$ / $u_y$ & 0.46\% / 0.18\% & 0.14\% / 0.47\% \\
Maximum deviation, $u_x$ / $u_y$ & 0.85\% / 0.42\% & 0.32\% / 1.71\% \\
Advance per cycle & 61.44~mm ($0.61L$) & 5.27~mm \\
\hline
\end{tabular}
\end{table}

\begin{figure}[t]
    \centering
    \includegraphics[width=1.05\linewidth]{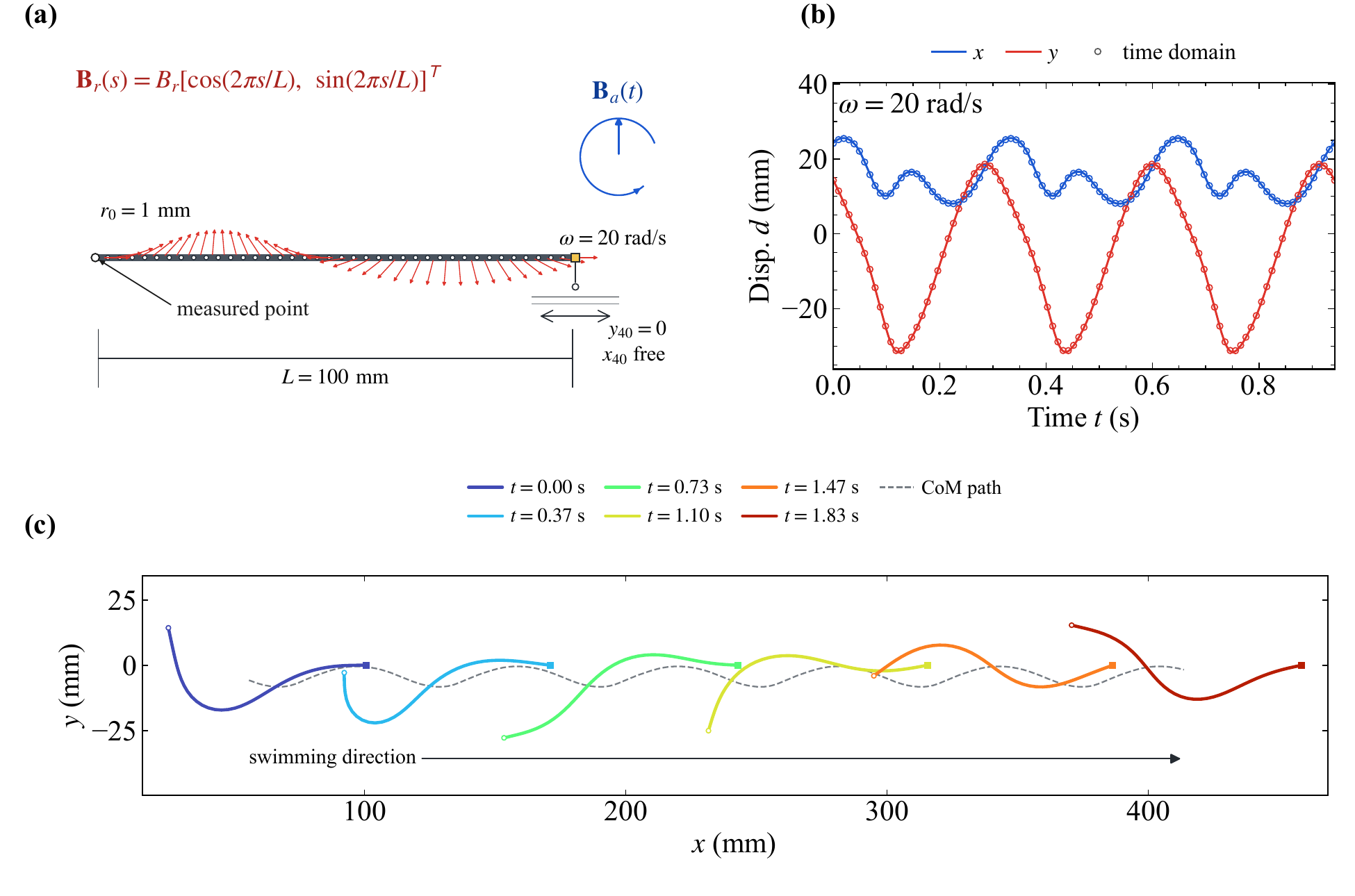}
    \caption{%
    Periodic swimming of a magnetically actuated rod.
    (a) Geometry and actuation: a rod of length $L=100$~mm and radius $r_0=1$~mm whose remanence
    completes one spatial turn, driven by a $1$~mT field rotating uniformly at $\omega=20$~rad/s;
    node~40 is constrained vertically and free horizontally.
    (b) Probe displacement from the HBM reconstruction (lines) and from time-domain integration
    (circles) at $\omega=20$~rad/s.
    (c) Swimming sequence in the laboratory frame, six shapes sampled $7/6$ of a period apart; the
    dashed line is the centre-of-mass path and the arrow the swimming direction.}
    \label{fig:swimming}
\end{figure}

\subsection{Magnetically Actuated Swimming Robot}
\label{sec:swimming}

We first examine how periodic bending of a magnetic rod produces
horizontal motion under anisotropic drag. The straight rod has a
length of $L=100$~mm and a radius of $r_0=1$~mm
(Fig.~\ref{fig:swimming}a). It is discretized with 40 nodes and 39
stretching and bending elements, giving 79 free degrees of freedom.
The material parameters are $E=10^5$~Pa and
$\rho_{\mathrm{m}}=10^3$~kg/m$^3$. The model uses
$\alpha_R=\beta_R=0$ and $g=0$.

The remanent magnetization along the rod is programmed as $\boldsymbol{B}_r(s)=B_r[\cos(2\pi s/L),\sin(2\pi s/L)]^{\mathsf{T}}$,
where $B_r=126$~mT and $s\in[0,L]$ is the arc length along the
undeformed rod. The applied field
$\boldsymbol{B}_a(t)=B_0[\sin\omega t,\cos\omega t]^{\mathsf{T}}$
rotates uniformly, with $B_0=1$~mT and $\omega=20$~rad/s.
Node~40 is constrained vertically and free horizontally. The drag
parameters are $\rho_f=10^3$~kg/m$^3$, $C_t=0.01$, $C_n=1.0$,
and $\varepsilon_v=10^{-6}$~m/s. The normal drag coefficient is
100 times the tangential coefficient, so the drag experienced by
each element depends strongly on its orientation as the rod bends.

To examine the periodic motion separately from the overall advance,
Fig.~\ref{fig:swimming}(b) shows the free-end displacement relative
to node~40, measured from the straight reference configuration.
Node~40 also supplies the reference degree of freedom in
Eq.~\eqref{eq:relative_gauge}. The relative displacement is
\begin{equation}
\begin{aligned}
    d_x(t)&=\bigl[q_x^{(1)}(t)-q_x^{(40)}(t)\bigr]-\bigl[q_x^{(1)}-q_x^{(40)}\bigr]^{\mathrm{ref}},\\
    d_y(t)&=\bigl[q_y^{(1)}(t)-q_y^{(40)}(t)\bigr]-\bigl[q_y^{(1)}-q_y^{(40)}\bigr]^{\mathrm{ref}},
\end{aligned}
    \label{eq:swim_probe}
\end{equation}
which removes the common horizontal translation from the probe signal.
At $H=13$, both displacement components agree with the time-domain
solution to within $0.5\%$ in RMS
(Fig.~\ref{fig:swimming}b and Table~\ref{tab:robot_verification}).
Increasing the order from $H=11$ to $H=13$ changes the mean speed
by only $1.3\times10^{-5}$~m/s.

The advance removed from the probe signal is visible in the
laboratory frame (Fig.~\ref{fig:swimming}c). The rod advances
$61.44$~mm per forcing cycle, or about $0.61$ body lengths.
HBM and time-domain integration give mean speeds of $0.19558$ and
$0.19534$~m/s, respectively, a difference of $0.12\%$
(Table~\ref{tab:robot_verification}). The six configurations are
sampled $7/6$ of a period apart, and the centre-of-mass path
stays within $7.8$~mm laterally.

\begin{figure}[t]
    \centering
    \includegraphics[width=1.05\linewidth]{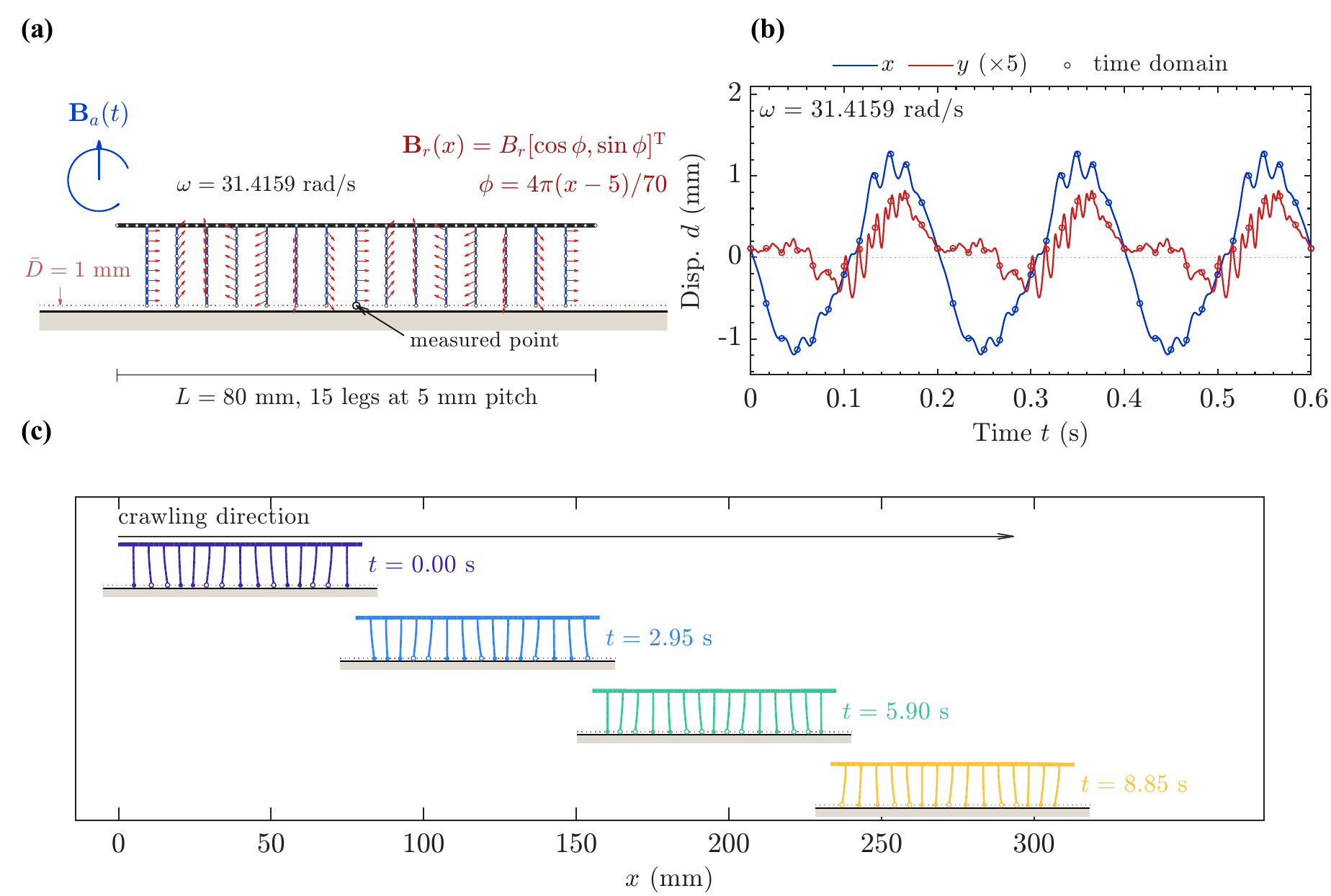}
    \caption{%
    Periodic crawling of a magnetically actuated robot.
    (a) Geometry and actuation: an $L=80$~mm body carrying 15 legs at a 5~mm pitch, with the remanence
    completing two turns along the body and the field rotating uniformly at $\omega=31.4159$~rad/s;
    the leg tips start 1~mm above the ground.
    (b) Probe displacement from the HBM reconstruction (lines) and from time-domain integration
    (circles) at $\omega=31.4159$~rad/s, with the vertical component enlarged fivefold.
    (c) Crawling sequence in the laboratory frame, with frames 14.75 periods apart; the arrow gives the
    crawling direction.}
    \label{fig:crawling}
\end{figure}

\subsection{Magnetically Actuated Crawling Robot}
\label{sec:crawling}

The crawler uses a spatial variation in the remanent magnetization
to stagger the actuation of neighboring legs (Fig.~\ref{fig:crawling}a).
The model has 169 nodes and 338 degrees of freedom. It consists of
a 49-node body of length $L=80$~mm and 15 legs, each with eight nodes.
The legs are $13.4$~mm long and spaced at a pitch of $5$~mm. Their tips
are initially $1$~mm above the ground. The model uses $E=10^6$~Pa,
$\rho_{\mathrm{m}}=10^3$~kg/m$^3$, $r_0=1$~mm, $\alpha_R=0.1$, and
$\beta_R=0$, giving a total mass of $0.883$~g. Gravity acts in the
$-y$ direction with $g=10$~m/s$^2$.

Only the legs carry remanent magnetization. Its direction varies
with position along the body according to
$\boldsymbol{B}_r(x)=B_r[\cos\phi,\sin\phi]^{\mathsf{T}}$, where
$\phi=4\pi(x-5~\mathrm{mm})/(70~\mathrm{mm})$ and $B_r=126$~mT.
The remanence completes two turns across the leg array, giving a
phase offset of $51.4^\circ$ between neighboring legs. The applied
field $\boldsymbol{B}_a(t)=B_0[\cos\omega t,\sin\omega t]^{\mathsf{T}}$
rotates at $\omega=31.4159$~rad/s with $B_0=4$~mT, so neighboring
legs are driven at successive phases of the field cycle.
The contact parameters are $\bar D=1$~mm and $K_c=10^3$~N/m.
The friction parameters are $\mu_k=0.3$ and
$\varepsilon_v=0.004$~m/s.

To examine the local motion during this gait, Fig.~\ref{fig:crawling}b
shows the displacement of the tip of leg~8 (node~113) relative to
the trailing body node~1, measured from the undeformed configuration.
Node~1 also provides the reference degree of freedom in
Eq.~\eqref{eq:relative_gauge}. The relative displacement removes the
net translation from the probe signal and is given by
\begin{equation}
\begin{aligned}
    d_x(t)&=\bigl[q_x^{(113)}(t)-q_x^{(1)}(t)\bigr]-\bigl[q_x^{(113)}-q_x^{(1)}\bigr]^{\mathrm{ref}},\\
    d_y(t)&=\bigl[q_y^{(113)}(t)-q_y^{(1)}(t)\bigr]-\bigl[q_y^{(113)}-q_y^{(1)}\bigr]^{\mathrm{ref}},
\end{aligned}
    \label{eq:crawl_probe}
\end{equation}
where $x$ and $y$ are the horizontal and vertical directions,
respectively.

The vertical motion of the monitored leg tip is more sensitive to
harmonic refinement than the mean crawling speed. The maximum
deviation of $d_y$ from the time-domain solution falls from $4.2\%$
at $H=32$ to $1.7\%$ at $H=50$. Further refinement to $H=80$ and
$H=100$ reduces this deviation to about $1.4\%$ and changes the mean
speed by at most $3.3\times10^{-7}$~m/s relative to $H=50$. We therefore
adopt $H=50$ for the result shown in Fig.~\ref{fig:crawling}b.
The fine oscillations in the probe waveform are consistent with
post-touchdown ringing. The first bending-mode angular frequencies
of the legs lie between $9\omega$ and $12.5\omega$ (approximately
$45$--$63$~Hz), and the response above the tenth harmonic is
concentrated in harmonics 11 to 18.

At the scale of the whole robot, touchdown and lift-off progress
along the body. Under the regularized friction law, this gait
advances $5.27$~mm per forcing cycle. HBM and time-domain integration
give mean speeds of $26.33$ and $26.36$~mm/s, respectively, a difference
of $0.11\%$ (Table~\ref{tab:robot_verification}).
The laboratory-frame snapshots in Fig.~\ref{fig:crawling}c are
$14.75$ periods apart, corresponding to about $77.7$~mm of mean
advance between frames and $233$~mm over the sequence.

\section{Conclusions}
\label{sec:conclusions}

In this work, we developed a unified computational framework combining discrete differential geometry (DDG) and the harmonic balance method (HBM) to investigate the nonlinear periodic dynamics of magnetically actuated flexible structures and soft robots.
The framework integrates geometrically nonlinear structural modeling, magneto-mechanical coupling, harmonic balance, numerical continuation, and Floquet stability analysis, enabling the direct computation of periodic responses, bifurcations, and their stability.
The proposed approach was first demonstrated through four representative structural examples, including a planar magnetic rod, a spatial helical magnetic rod, a magnetic plate, and a two-dimensional continuum joint.
These examples revealed a range of nonlinear dynamic phenomena, including nonlinear resonance, coexisting periodic solutions, fold bifurcations, and stable period-doubled responses.
The framework was further extended to magnetic soft robotic locomotion by introducing a relative-periodic formulation that accounts for net translation and velocity-dependent environmental interactions.
Two robotic applications, involving magnetic swimming and crawling, demonstrated the capability to simultaneously predict periodic deformation and mean locomotion speed under anisotropic fluid drag and frictional contact, respectively.
Harmonic convergence studies and comparisons with independent time-domain integration confirmed the accuracy of the computed periodic responses and locomotion speeds.
Furthermore, the applicability of the frequency-domain formulation to different structural discretizations and nonlinear interaction models demonstrates its versatility in handling a broad range of magnetically actuated flexible systems.

Overall, the proposed framework provides a systematic computational approach for characterizing nonlinear resonance, bifurcations, stability, and locomotion in magnetic soft structures and robotic systems.
These capabilities offer a computational foundation for understanding their nonlinear dynamic behavior and supporting the analysis, design, and dynamic optimization of magnetic soft robots under periodic actuation.

\appendix

\section*{Acknowledgments}
We acknowledge the start-up funding from Newcastle University, UK. M. H and A. G. also acknowledge the support from the Engineering and Physical Sciences Research Council (EPSRC) under grant EP/Z535710/1.
The authors also used ChatGPT to assist in the generation of Fig. 1 and in improving the language of the manuscript.
All AI-assisted outputs were carefully reviewed and verified by the authors, who take full responsibility for the final content of the manuscript.

\section*{Conflict of interest}
The authors declare that they have no conflict of interest.

\section*{Availability of data}
The datasets generated during the current study are available from the corresponding author on reasonable request.

\section*{Availability of Code}
The code generated during the current study are available from the corresponding author on reasonable request.

\bibliographystyle{spphys}
\bibliography{paper}


%


\end{document}